\documentclass[11pt]{article}

\usepackage{acl} %[preprint]

\usepackage{times}
\usepackage{latexsym}

\usepackage[T1]{fontenc}
\usepackage[utf8]{inputenc}

\usepackage{microtype}

\usepackage{inconsolata}

\usepackage{graphicx}
\usepackage{booktabs}   % \toprule \midrule \bottomrule \cmidrule \addlinespace
\usepackage{amsfonts}
\usepackage{multirow}   % \multirow in Table 1
\usepackage{amsmath}    % \text{} inside the $_\text{self}$ subscripts
\usepackage{array}          % better column specs; load before siunitx
\usepackage{siunitx}        % decimal-aligned numeric columns
\usepackage{colortbl}       % \rowcolor for greying the prompting rows
\usepackage{threeparttable} % proper table footnotes (e.g. the ft-parabridge note)
\usepackage{makecell}       % two-line header cells, \thead
\usepackage{graphicx}       % only if you resort to \resizebox
\usepackage{comment}
\usepackage{tcolorbox}

\usepackage{booktabs}
\usepackage{makecell}
\usepackage{graphicx}

\usepackage{enumitem}
\usepackage{xcolor}

\definecolor{promptframe}{HTML}{7FA8A3}
\definecolor{promptheader}{HTML}{4F7F79}
\definecolor{promptbg}{HTML}{F4FAF9}
\definecolor{lavender}{HTML}{EDE7F6}

\usepackage{bm}

\title{Heard but Not Spoken: Locating and Mitigating the Paralinguistic Bottleneck in Spoken Language Models with Warning-Elicited Preference Training}
\author{
  Hsiao-Ying Huang\textsuperscript{1},
  Abdelrahman Mohamed\textsuperscript{2}\thanks{This work was conducted entirely at National Taiwan University.},
  Hung-yi Lee\textsuperscript{1} \\
  \textsuperscript{1}National Taiwan University \\
  \textsuperscript{2}Meta Superintelligence Lab \\
  \texttt{monicahuangml1@gmail.com}
}

\begin{document}
\maketitle
\begin{abstract}
Spoken language models (SLMs) struggle to produce paralinguistically appropriate responses in speech-to-speech interaction, but the source of these failures remains unclear. 
We examine three functional requirements in response generation --- perception, decision, and realization --- and find that paralinguistic attributes are linearly decodable from hidden states, but do not consistently guide appropriate response decisions. 
The Behavior-Warning prompting improves response content more than delivery, while attribute-related separation regarding speech realization diminishes toward the final speech-generation layers and is not reliably strengthened by prompting. 
We therefore propose Warning-Elicited Direct Preference Optimization, which uses the SLM's own guideline-elicited responses as preference supervision, enabling paralinguistic-aware single-pass generation without extra guidance. % without additional inference-time guidance. 
Our best variant improves overall win-rates against a fixed reference from 37.0\% to 58.1\% on SpeechParaling-Bench and from 33.2\% to 53.6\% on EchoMind, also surpassing its source two-pass prompting condition.
% Compared with a fixed reference on SpeechParaling-Bench and EchoMind benchmarks, our best variant achieves 58.1\% and 53.6\% overall win-rates, outperforming the 52.1\% and 49.6\% of its source two-pass prompting condition. %On SpeechParaling-Bench and EchoMind compared against the baseline
Training further improves paralinguistic alignment and late-layer speech-channel separation while preserving general capability on VoiceBench.

\end{abstract}

\section{Introduction}
\label{sec:intro}

Spoken language models (SLMs) integrate speech understanding and generation within a unified architecture, enabling increasingly natural speech-to-speech (S2S) interaction~\cite{defossez2024moshi,zeng2024glm,xu2025qwen3,ding2025kimi,wu2025step}. 
Yet appropriate spoken interaction requires more than understanding the words alone. 
The same sentence, spoken by a playful child or an exhausted adult, sincerely or sarcastically, can convey different situations and communicative intentions, calling for different responses. 
A capable SLM must therefore interpret linguistic and paralinguistic information to understand the speaker's situation, and use that understanding to determine both \textit{what} to say (\textit{content}) and \textit{how} to say it (\textit{delivery}). 
We refer to this ability as \textbf{paralinguistic awareness}. 
Recent benchmarks, however, reveal substantial shortcomings in this capability across current SLMs~\cite{yang2026paras2s,liu2026speechparaling,zhou2026echomind}.

\begin{figure}[t]
\centering
\includegraphics[width=0.54\textwidth]{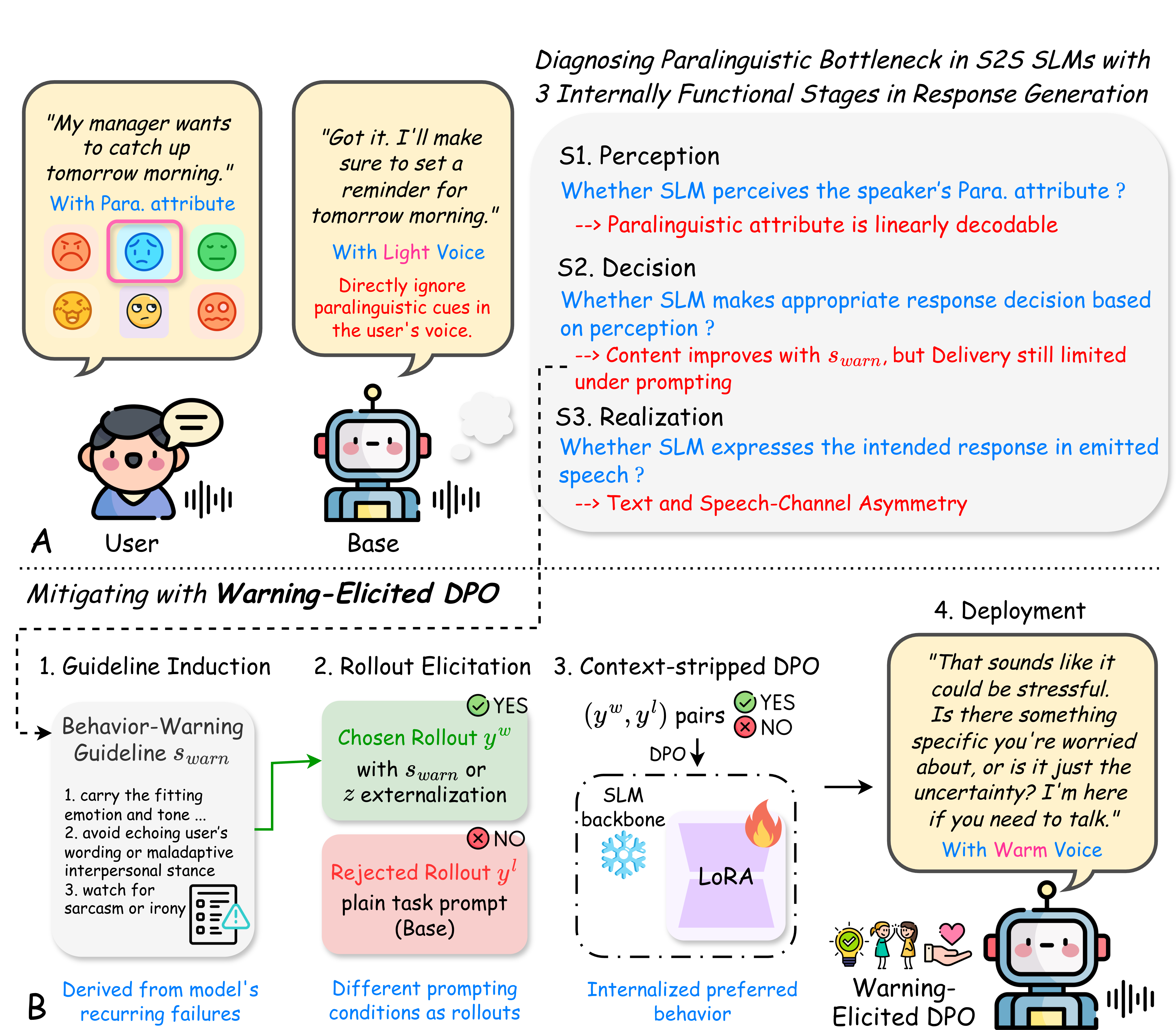} %_final.png} %Figs/warning-elicited-DPO-final.drawio.png, single-column-overview.png} %%\columnwidth\textwidth]
\caption{Framework Overview; take a user utterance with the "Emotion: Depressed" label as an example. 
}
\label{fig:overview}
\vspace{-10pt}
\end{figure}

% Where do these failures arise? 
An inappropriate spoken response may stem from failing to perceive the speaker's paralinguistic cues (\textit{perception}), failing to use that information to decide on an appropriate response (\textit{decision}), or failing to express the intended response in generated speech (\textit{realization}). 
These distinct failures can produce similar observable behaviors, yet call for different remedies. 
Existing evaluations primarily assess final responses or isolated behavioral tasks~\cite{yang2026paras2s,liu2026speechparaling,zhou2026echomind}, leaving unclear where paralinguistic information fails to translate into appropriate spoken behavior. 
Meanwhile, existing remedies rely on additional resources, including curated demonstrations, or distilled reward models, etc.~\cite{chen2025goat,geng2025osum,yang2026paras2s,jia2026reflecting}. %, or separately trained evaluators
This raises our research questions: \textit{Where does paralinguistic awareness break down along the path from incoming speech to spoken response, and can the model's own improved behaviors help overcome this bottleneck?}

We investigate these questions by examining three successive functional requirements ---\textit{perception}, \textit{decision}, and \textit{realization} --- through complementary analyses (Figure~\ref{fig:overview}A). 
We find that paralinguistic attributes are linearly decodable from the model's hidden states; however, this information does not consistently guide appropriate response decisions. 
Prompting with \textit{behavior-warning guidelines} derived from the model's recurring failures substantially improves response content but yields smaller gains in delivery. 
At the realization stage, attribute-related separation diminishes sharply toward the final speech-generation layers, while warning-guided prompting yields no reliable increase in speech-channel output-distribution separation. 
These findings suggest that inference-time prompting can improve response decisions without fully addressing limitations in spoken delivery, motivating a post-training approach.

We propose \textsc{Warning-Elicited Direct Preference Optimization (DPO)}, which uses the SLM's own improved responses elicited by behavior-warning guidelines, optionally accompanied by self-generated response plans, as preference supervision (Figure~\ref{fig:overview}B). 
Guideline-elicited responses are paired with plain-prompt responses, with both scored under the plain prompt during optimization, enabling single-pass inference without additional guidance. %and both are optimized under the plain prompt, enabling single-pass inference without additional guidance. 
Evaluated against a common fixed reference, our best variant, DPO-Mixed, achieves overall win-rates of 58.1\% on SpeechParaling-Bench and 53.6\% on EchoMind, exceeding those of supervised fine-tuning (SFT), on-policy distillation, and its source two-pass prompting condition. %Across SpeechParaling-Bench and EchoMind, our best variant, DPO-Mixed, achieves overall win-rates of 58.1\% and 53.6\%, outperforming SFT, on-policy distillation, and its source two-pass prompting condition. 
Training also improves paralinguistic alignment and late-layer speech-channel separation while preserving overall general capability on VoiceBench.
Our main contributions are:
\begin{comment}
We propose \textsc{Warning-Elicited Direct Preference Optimization (DPO)}, which uses behavior-warning guidelines to elicit improved spoken responses as preference supervision (Figure~\ref{fig:overview}B). Conditioned on these guidelines, optionally accompanied by a self-generated response plan, the model produces chosen rollouts, paired with its responses under the plain prompt as rejected rollouts. %(base)
Both responses are optimized under the plain prompt, without the additional instructions used to elicit the chosen responses. 
This enables the model to learn from its own improved behaviors without externally generated response demonstrations, a learned reward model, or additional inference-time passes. 
Across SpeechParaling-Bench and EchoMind, our best variant, \texttt{DPO-Mixed}, achieves overall win-rates of 58.1\% and 53.6\%, respectively, outperforming supervised fine-tuning, on-policy distillation, and even the two-pass prompted condition from which it learns. 
Beyond improving response content, \texttt{DPO-Mixed} further improves the paralinguistic alignment of generated speech and exhibits stronger late-layer attribute-related separation in the speech channel, while preserving overall general capability on VoiceBench.
Our main contributions are:    
\end{comment}
\begin{itemize}
    \item Our stage-wise diagnosis within the response generation process reveals that paralinguistic information is accessible within SLMs but is not consistently translated into appropriate response decisions and spoken delivery. %We diagnose paralinguistic-aware S2S generation through complementary analyses of perception, decision, and realization, identifying gaps between accessible cues and spoken responses.
    \item We introduce Warning-Elicited DPO, which learns from the SLM's own guideline-elicited responses without per-pair preference judgments or an extra reward model. %additional inference-time guidance.
    \item We demonstrate improvements over prompting and alternative post-training objectives on two paralinguistic-aware S2S benchmarks, alongside stronger late-layer speech separation and preserved general capability.
\end{itemize}

\section{Related Work}

\paragraph{Paralinguistic-Aware Spoken Dialogue.}
End-to-end SLMs enable linguistic and paralinguistic cues to jointly inform spoken responses~\cite{defossez2024moshi,zeng2024glm,wu2025step}. 
Prior work improves paralinguistic-aware S2S dialogue through multi-stage SFT~\cite{chen2025goat,geng2025osum}, reflection-augmented generation~\cite{jia2026reflecting}, and SFT followed by reward-model-guided GRPO~\cite{yang2026paras2s}. 
Benchmarks reveal persistent response-level limitations in current SLMs~\cite{yang2026paras2s,liu2026speechparaling,zhou2026echomind}, but their evaluations do not directly localize failures within S2S response generation. %do not directly identify where these failures arise during generation. % their behavioral evaluations do not directly localize failures within S2S response generation.
We investigate this gap through complementary behavioral and representation-level analyses.

\paragraph{Preference Learning and Self-Generated Supervision.}
DPO learns from chosen--rejected pairs without a separate reward model~\cite{rafailov2023direct}. 
Align-SLM extends DPO to speech generation using preferences constructed from external LLM-based semantic scores~\cite{lin2025align}. 
Alternatively, on-policy self-distillation (OPSD) learns from token-level supervision provided by a better-conditioned view of the same model~\cite{zhao2026self,agarwal2024policy}, as applied to paralinguistic-aware speech-to-text dialogue in ParaBridge~\cite{wang2026parabridge}. 
We instead use failure-derived guidelines to elicit spoken-response preferences from the same SLM for sequence-level DPO, transferring the improved behavior into single-pass inference without per-pair preference judgments and on-policy rollouts during training.

\section{Problem Formulation}
\label{sec:formulation}

A spoken language model (SLM) takes a system prompt $s$ and a user utterance $\mathbf{x}_{\rm in}$ as input, and generates a spoken response containing both text and speech tokens, either as an interleaved sequence or as parallel streams. We refer to positions of generated text and speech tokens as \textit{text-token positions} and \textit{speech-token positions}, respectively. %occupied by

Beyond linguistic content, $\mathbf{x}_{\rm in}$ conveys \textit{paralinguistic} information, characterized by dimensions $d$ such as emotion, attitude, age, and gender. 
Each dimension has a set of attributes $\mathcal{A}_d$, where $a \in \mathcal{A}_d$ denotes a particular attribute. 
Our goal is to enable SLMs to use these cues to generate spoken responses appropriate in both \textit{content} (what is said) and \textit{delivery} (how it is said).

\section{Locating the Gap}
\label{sec:gap}

\begin{comment}
Responding appropriately in an S2S interaction requires three things to go right: the model has to register the paralinguistic attribute besides semantics, settle on a response that is an appropriate continuation given it, and render that response in the speech it emits. %(to an utterance, paralinguistic cue)
When the response is wrong, the output alone does not say which of the three failed, because all three produce the same symptom.    
\end{comment}

We diagnose three functional requirements of paralinguistic-aware S2S interaction using complementary measurements.
\textbf{Perception} examines explicit attribute recognition and linear decodability from hidden states (\S\ref{sec:perception}).
\textbf{Decision} evaluates textual response plans specifying intended content and delivery (\S\ref{sec:decision}).
\textbf{Realization} measures attribute-related separation in output-token distributions and hidden representations across speech and text channels (\S\ref{sec:realization}).
The recognition and decision probes use the Situational Adaptation (sit-ada) subset of SpeechParaling-Bench~\cite{liu2026speechparaling}, while the representation-level analyses use our self-constructed speech corpus, which provides more samples across five paralinguistic dimensions. 
Dataset details are provided in \S\ref{sec:setup} and Appendix~\ref{app:inventories}.
These are successive functional requirements, not separate computational modules or inference stages. % of SLMs.

\subsection{Perception}
\label{sec:perception}

We first test whether the model can explicitly identify paralinguistic attributes from incoming speech. 
On the sit-ada set, we ask the model to select the attribute conveyed by each utterance from the candidate labels of a given dimension (Figure~\ref{app:perception-probe-prompt}).
Recognition accuracy ranges from 59.0--81.2\% across four dimensions, exceeding chance levels (Table~\ref{app:mcq}). %SpeechParaling-Bench,  of 11.1--20.0\%

We next test whether these attributes are encoded in the model's hidden representations when generating spoken response. 
Using our constructed corpus covering five dimensions, we train multinomial logistic probes on hidden states at speech-token positions.
We append the same neutral completion to each input, aligning the probed positions while varing the user utterance.
To control for probe capacity, we report selectivity relative to probes trained on permuted labels~\cite{hewitt2019designing}.
At layer 24, macro AUC ranges from 0.798 to 0.991, with AUC-selectivity of 0.272--0.514 (Table~\ref{tab:probe}). 
Probing freely generated completions yields weaker results but introduces additional positional and contextual confounds (Appendix~\ref{app:probe-details}).

\subsection{Decision}
\label{sec:decision}

To examine response decisions independently of perception errors, we provide the annotated paralinguistic attributes of each sit-ada utterances and ask the model to externalize a textual response plan $z=(z_C,z_D)$ (Figure~\ref{app:decision-probe-prompt}).
$z_C$ specifies the exact response content, while $z_D$ describes its intended vocal delivery, including tone, pace, or other speaking characteristics.
An LALM judge rates each component's appropriateness to the user utterance on a 0--3 scale (Table~\ref{tab:decision}).
These ratings assess intended response decisions in text, rather than the quality of generated speech, not directly comparable with the speech evaluation metrics in \S\ref{sec:setup}. %and are, expressed, scores

We compare the plain task prompt $s_0$ (Base) with additional conditioning: behavior-warning guidelines $s_{\rm warn}$ (+Warn, Fig.~\ref{app:guidelines}, \S\ref{sec:guidelines}), a self-generated description of the user's situation (+Situ), or a reference description provided by a stronger external model (+Situ$^*$).
We also combine the guidelines with the reference description (+Warn+Situ$^*$).
The reference conditions help assess whether more informative situational context improves response planning.
Under Base, intended content and delivery score 1.75 and 1.26, respectively. 
Guidelines raise content to 2.42 (+0.67), but delivery to only 1.54 (+0.28). %Warning g
In contrast, providing the reference situational description yields a smaller content gain (+0.03) but a larger delivery gain (+0.35).
Combining reference context with warnings produces the highest delivery score (1.85), at the expense of some content improvement (Table~\ref{tab:decision}).
Across additional prompting conditions (Tables~\ref{app:decision},~\ref{app:prompting}), intended delivery remains at most 2.09, whereas content reaches 2.85. 
These results suggest that appropriate content decisions are more readily elicited through  prompting than delivery decisions. %, and neither is evaluated here in actual generated speech.

\providecommand{\ci}[2]{{\scriptsize$[#1,\,#2]$}}

% TABLE 1  (Sec. 3.1)  Perception: linear probe on hidden states
\begin{table}[t]
\centering
\small
\setlength{\tabcolsep}{4pt}
\begin{tabular*}{\columnwidth}{@{\extracolsep{\fill}} l c cccc}
\toprule
Dimension & $k$ & Acc.\ (\%) & Acc-sel. & AUC & AUC-sel. \\
\midrule
Emotion  & 8 & 71.7 & 0.591 & 0.949 & 0.446 \\
Age      & 4 & 84.6 & 0.599 & 0.969 & 0.478 \\
Attitude & 6 & 68.2 & 0.515 & 0.922 & 0.426 \\
Sarcasm  & 2 & 72.4 & 0.196 & 0.798 & 0.272 \\
Gender   & 2 & 95.4 & 0.456 & 0.991 & 0.514 \\
\midrule
Mean     & --- & 78.5 & 0.471 & 0.926 & 0.427 \\
\bottomrule
\end{tabular*}
\caption{Linear probes on hidden states at layer 24, under fixed completion.
$k$ is the number of attribute classes per dimension. %; $n$ ranges from 230 to 800 per dimension. 
Selectivity (sel.) is the accuracy (Acc., or macro-AUC) minus that of a probe trained on permuted labels. %identical probes trained on permuted labels
Results under in-distribution completion (freely generated rollouts) are in Table~\ref{app:probe-indist}. % (own response rollouts) % Majority baselines, per-dimension $n$, and results 0.591 0.599 0.515 0.456 0.196 0.471 0.620 0.519 0.570 0.441 0.170 0.464
}
\label{tab:probe}
\end{table}
\begin{table}[t]
\centering
\small
\setlength{\tabcolsep}{5pt}
\begin{tabular*}{\columnwidth}{@{\extracolsep{\fill}} l cc}
\toprule
Setting & Content & Delivery \\
\midrule
Base            & 1.75 & 1.26 \\
+Warn             & \textbf{2.42} & 1.54 \\
+Situ             & 1.47 & 1.34 \\
+Situ$^{*}$       & 1.78 & 1.61 \\
+Warn +Situ$^{*}$ & 2.00 & \textbf{1.85} \\
\bottomrule
\end{tabular*}
\caption{Decision probe on SpeechParaling-Bench. 
The model's externalized plan in text is scored for content and delivery components on a 0--3 rubric each. %; the probe therefore scores text. %, not generated speech, and these scores are not comparable to those in Table~\ref{tab:main}. 
% A star marks a block supplied by a stronger external model: \emph{+Situ} is a situational description the model writes itself, \emph{+Situ$^{*}$} one written by \texttt{gemini-3.1-pro}. 
Per-dimension scores are in Table~\ref{app:decision}.
}
\label{tab:decision}
\end{table}
 
\subsection{Realization}
\label{sec:realization}

Even when a model can form an appropriate response decision, it remains unclear whether the information expressing that response continues to influence generation. %intention, needed to 
In particular, paralinguistic cues may affect intermediate representations without producing corresponding differences in the final text or speech output.
To investigate the realization ability, we track attribute-related separation across hidden layers and output-token distributions. %this possibility

Using our constructed speech corpus, we form attribute-contrast pairs: user utterances with different attributes within the same dimension. %expressing
Within pairs, we compare hidden representations and next-token distributions under a fixed completion. %an identical, allowing positions to be aligned across inputs. %the model's
Because the utterances are not matched in linguistic content, the measured differences may reflect unrelated variation. %also
We thus subtract the corresponding distance between same-attribute utterances to partially control these differences. %therefore, for
For a distance measure $f$ and distribution $h$, we define \textit{Effective Separation} as $ \Delta_d[f] = \mathbb{E}_{a\neq a'} f(h_a,h_{a'})-\mathbb{E}_{a=a'} f(h_a,h_{a'}).$
%\] %%\begin{equation} \end{equation}
% $f$ measures the distance between model representations or next-token distributions conditioned on the two utterances under the same completion.
We instantiate $f$ as cosine distance (COS-D) between hidden representations or symmetric KL divergence between next-token distributions, evaluated separately at text- and speech-token positions.
Details are in Appendix~\ref{app:attribute-divergence-details}.

\paragraph{Output-distribution separation.}
Under Base, paralinguistic contrasts induce positive but numerically small effective KL in speech-token distributions (Table~\ref{tab:realization}).
Warning-guided prompting does not strengthen this separation: the pooled speech-channel effective KL changes from $0.335$ to $0.306$ ($\times 10^{-3}$), whereas the text-channel estimate increases from $2.412$ to $2.661$ ($\times 10^{-2}$).
Thus, improved response decision under +Warn is not accompanied by increased attribute-related separation in the speech-token output distributions. %planning

\paragraph{Layerwise representation separation.}
Tracking effective COS-D across layers reveals a marked attenuation of attribute-related differences toward speech generation (Figure~\ref{fig:layerwise-overlay}, Table~\ref{app:layerwise}).
Under Base, speech-channel separation decreases from $7.8$ at layer 20 to $0.3$ at layer 28 ($\times 10^{-4}$), whereas text-channel separation increases from $21.1$ to $66.1$.
Although +Warn increases speech-channel separation at some intermediate layers, the late-layer decline persists (Table~\ref{app:layerwise_situation_warn}).
This suggests that paralinguistic cues influence intermediate speech-token representations more strongly than the final representations, offering a possible explanation for why improved response decision do not consistently translate into appropriate spoken delivery.%intentions

\subsection{Implications of the Diagnosis}
\label{sec:implications}

These analyses together suggest that the challenge extends beyond recognizing paralinguistic cues.
Even when speaker attributes are accessible or explicitly provided, the model does not consistently form appropriate response decisions, particularly for delivery. %intentions
Moreover, improved response planning under warning-guided prompting is not accompanied by stronger separation in speech-token output distributions or the removal of late-layer attenuation.
This gap motivates post-training that learns from guideline-elicited responses rather than relying solely on inference-time guidance.

\begin{table}[t]
\centering
\small
\setlength{\tabcolsep}{4pt}
\newcommand{\effstar}[1]{%
  #1\makebox[0pt][l]{\textsuperscript{*}}%
}
\begin{tabular*}{\columnwidth}{@{\extracolsep{\fill}} lccccc@{}}
\toprule
& & \multicolumn{2}{c}{Speech}
& \multicolumn{2}{c}{Text} \\
\cmidrule(lr){3-4}\cmidrule(lr){5-6}
Dimension & Pairs
& Base & +Warn
& Base & +Warn \\
\midrule
Emotion  & 28 & 0.419 & 0.368 & 39.02 & \effstar{45.54} \\
Attitude & 15 & 0.276 & 0.234 & 19.18 & 22.17 \\
Age      &  6 & 0.353 & 0.316 & 12.74 & 12.12 \\
Sarcasm  &  1 & 0.130 & 0.091 & 20.34 & 17.81 \\
Gender   &  1 & 0.198 & 0.255 &  9.87 &  1.83 \\
\midrule
\multicolumn{6}{@{}l}{\emph{Aggregate, pooled over emotion, attitude, and age}} \\
Pooled & 49 & 0.335 & 0.306 & 24.12 & \effstar{26.61} \\ %0.349, 0.306, 23.65, 26.61 || \effstar{0.335} & \effstar{24.12} \\ DPO-Mixed & 49 & \effstar{0.461} & \effstar{42.82} \\
\bottomrule
\end{tabular*}
\caption{Realization evidence. 
Effective KL divergence ($\times 10^{-3}$) of the output distribution for attribute-contrast paris under fixed completion in training set, comparing Base and behavior-warning-guided inference (+Warn).
% The pooled row includes emotion, attitude, and age (49 pairs).
$^{*}$ indicates that the 95\% paired bootstrap confidence interval for +Warn minus Base excludes zero.
}
\label{tab:realization}
\end{table}

\section{Methodology}

We propose \textsc{Warning-Elicited DPO} (DPO-Mixed), a post-training method that aims to have the model produce better rollouts by itself as its own supervision. %responses by itself and use those rollouts as its own supervision. 
And \S\ref{sec:gap} identified that addition of \textbf{behavior-warning guidelines} measurably improves the model's decision and requires no stronger model.
We apply the prompting condition when constructing the training data, so that the improvement is achieved internally without extra conditioning at inference time. %it when the training data is built, so that the improvement is achieved internally without extra conditioning at inference time. %conditioning on external information at inference time. %rather than at inference time
% \S\ref{sec:results} shows that it also exceeds what the prompt itself achieves, on both benchmarks.
This section describes how we derive the \textbf{Behavior-Warning Guidelines}, use them to elicit rollouts, convert the rollouts into preference pairs, and train on them (3038 training and 97 validation items).

\subsection{Deriving the behavior-warning guidelines}
\label{sec:guidelines}

The guidelines are induced from the model's own failures rather than written by us.

On a development set held out from both the training set and the benchmarks, we judge base-model responses (Step-Audio2-mini under $s_0$) pairwise against a fixed reference baseline, with an MLLM judge that hears the response audio and is required to state its reasoning. 
We keep each lost sample with the user transcript, the ground-truth attribute, the model's reply transcript, and the judge's reasoning, which we call the sample's \textit{rationale}. %Every lost sample is kept together
The rationale carries the response's acoustic observations into an otherwise text-only analysis. %; without rationale, delivery failures would reach no later step. % delivery failures are not visible in a transcript, so without it they would reach no later step and the procedure would reduce to content analysis.

Each loss is then shown to a labeller from a different LLM family than the judge, which names the primary failure mechanism in free text with no label set supplied. 
We collapse the free-text labels into a \textit{taxonomy} of six mutually exclusive mechanisms. 
Four of them account for most of the losses: affective prosody mismatch, parroting of the user's wording, maladaptive interpersonal stance, and age-register mismatch.
% The free-text labeling are further collapsed into a taxonomy of six mutually exclusive mechanisms, affective prosody mismatch, parroting of the user's wording, maladaptive interpersonal stance and age-register mismatch among them. 
% We relabel the same losses against the collapsed fixed taxonomy and report agreement, including against a human-labelled subset.

Each mechanism becomes one imperative rule.
Importantly, the resulting \textit{Behavior-Warning Guideline} is fixed for the whole inference run and carries no per-sample information (attribute or per-item decision), which is what separates it from the reference blocks and any other prompting condition. 
We apply the same \textit{Guideline} to the other SLM backbones in Table~\ref{tab:main}, where it also improves them.

Five of the six rules in \textit{Guideline} primarily concern response content, while one explicitly addresses vocal delivery (Figure~\ref{app:guidelines}). %: \textit{``Let your voice genuinely carry the fitting emotion and match the level in the right direction --- softer and slower for a tired, sad or unwell user, brighter for an excited one --- not a flat tone.''}
The ablation in Table~\ref{tab:guideline-ablation} shows that the delivery-focused rule improves \textit{Paralinguistic Alignment}, whereas the content-focused rules yield larger gains in \textit{Content Relevance} (aspect-specific metrics in \S\ref{ssec:evaluation}).  
But the full guidelines improve content more than delivery (+Warn in Table~\ref{tab:guideline-ablation}, \S\ref{sec:decision}). %, without reliably increasing speech-channel output-distribution separation (§4.3). 
These findings suggest that limitations in spoken delivery persist despite explicit delivery guidance.
\begin{comment}
Five of the six rules in \textit{Guideline} concern content and one concerns delivery: \textit{``Let your voice genuinely carry the fitting emotion and match the level in the right direction --- softer and slower for a tired, sad or unwell user, brighter for an excited one --- not a flat tone.''} 
% The composition is worth stating, because 
\S\ref{sec:decision} and Ablation Table~\ref{tab:guideline-ablation} show the delivery rule yielding smaller gain even though it is present; thus, delivery is barely reachable through prompting, rather than under-served by the instruction. %(refer to Ablation Table~\ref{tab:guideline-ablation})%, Fig.~\ref{fig:layerwise-overlay} %delivery is not under-served by the instruction, it is barely reachable through prompting. 
The full block is in Figure~\ref{app:guidelines}.    
\end{comment}

\subsection{Eliciting rollouts}
\label{sec:elicit-rollouts}

We generate response rollouts under three prompting conditions: \texttt{Base} ($[s_0]$), \texttt{+Warn} ($[s_0,s_{\rm warn}]$), and \texttt{+Warn+Plan} ($[s_0,s_{\rm warn},z]$). %Direct
Here, $[\,\cdot\,]$ denotes concatenation of system-prompt blocks, with $s_0$ the plain task description, $s_{\rm warn}$ the fixed behavior-warning guidelines (\S\ref{sec:guidelines}) and $z$ the guideline-improved self-generated decision plan. % and $s_{\rm warn}$ the fixed behavior-warning guidelines derived in \S\ref{sec:guidelines}. 
The user utterance remains unchanged across conditions.

\texttt{+Warn+Plan} with externalized plan requires two inference passes. 
In the first pass, the model generates a response plan $z=(z_{\mathrm C},z_{\mathrm D})$ under the behavior-warning guidelines, specifying the intended spoken content and delivery. 
In the second pass, this plan is appended to the system prompt to condition spoken-response generation. 
By contrast, \texttt{Base} and \texttt{+Warn} generate responses in a single pass. %Direct
These prompting conditions are used to elicit training rollouts and also serve as inference-time baselines in \S\ref{sec:experiments}. 
% All post-trained models instead generate responses under $s_0$ alone in a single pass. %, without the additional guidance or planning pass.

\begin{comment}
A rollout is a response the model produces under a given prompt condition. 
Three conditions supply our training data: \texttt{Direct} ($[\,s_0\,]$), \texttt{+War} ($[\,s_0, s_{\text{warn}}\,]$), and \texttt{+Warn+Plan} ($[\,s_0, s_{\text{warn}}, z\,]$), the last of which additionally externalizes a decision plan.

The third condition costs two forward passes. 
A first pass elicits $z = (z_{\mathrm{C}}, z_{\mathrm{D}})$ with the guidelines present; $z$ is then placed in the system prompt for a second pass that produces the response. 
Because the first pass runs under the guidelines, $z$ inherits the improvement they produce (\S\ref{sec:decision}). 
The cost matters in inference (\S\ref{sec:results}): the \texttt{+Warn+Plan} prompt condition needs two passes per response, whereas the post-trained model is decoded once under $s_0$.    
\end{comment}

\subsection{Constructing preference pairs}
\label{sec:preference_pairs}
For each training input, we pair a chosen rollout with the rejected one from \texttt{Base}. % Direct % ($[\,s_0\,]$). %For each training input, we pair a response produced under a rollout condition, as the chosen response, with the response produced under $[\,s_0\,]$, as the rejected one.
\texttt{Plan} setting takes the chosen response from \texttt{+Warn+Plan} throughout. %($[\,s_0, s_{\text{warn}}, z\,]$)
\texttt{Mixed} setting takes it from \texttt{+Warn} on the Attitude and Sarcasm subsets and from \texttt{+Warn+Plan} elsewhere, because the plan externalization does not help on the two dimensions (Table~\ref{app:prompting}). % ($[\,s_0, s_{\text{warn}}\,]$)($[\,s_0, s_{\text{warn}}, z\,]$) ;(563 and 268 items)
Thus, the preference label comes from the condition rather than from a judgment on each pair, so no judge enters the training loop; the cost is some label noise where a particular rollout happens not to be the better response. 
No stronger external model and no distilled reward model take part in the process.

\subsection{Training objectives}
\label{sec:objectives}

\paragraph{Warning-Elicited DPO.}
Let $\pi_\theta$ be the trainable policy, $\pi_{\rm ref}$ the frozen reference, and $(y^w,y^l)$ a chosen--rejected response pair. 
We optimize
\begin{equation}
\mathcal{L}_{\rm WE-DPO}
= -\mathbb{E}\log\sigma
\left[\beta(\Delta_w-\Delta_l)\right],
\label{eq:dpo}
\end{equation}
where
$\Delta_{\cdot}=
\log\pi_\theta(y^\cdot\mid x,s_0)
-\log\pi_{\rm ref}(y^\cdot\mid x,s_0)$~\cite{rafailov2023direct}.
Each response $y$ contains interleaved text, speech, and control tokens, whose log-likelihoods are summed uniformly. %\footnote{Refer to Appendix~\ref{app:channelweight}} %completion
Both responses are scored under $s_0$, regardless of the prompting condition used to elicit them. 
We train with LoRA~\cite{hu2021lora}, so $\pi_{\rm ref}$ is the same network with the adapter disabled, and the KL anchor is the policy the adapter departs from. % using the base model with its adapter disabled as $\pi_{\rm ref}$.

\paragraph{Comparison Objectives.}
We compare against two other common objectives. % consuming the similar rollouts.
\textbf{SFT} maximizes the likelihood of the same chosen rollouts.
\textbf{On-Policy Self-Distillation (OPSD)}~\cite{agarwal2024policy,zhao2026self} matches a student's token distributions under $s_0$ to those of the same model under a better-conditioned teacher view:
\begin{equation}
\mathcal{L}_{\rm OPSD} = \mathbb{E}_{y \sim \pi_\theta(\cdot \mid x, s_0)}
  \sum_{t} \mathrm{JSD}_{\lambda}\!\left(
    p_t^{\mathrm{T}} \,\middle\|\, p_t^{\mathrm{S}} \right),
\label{eq:opsd}
\end{equation}
where $p_t^{\cdot} = \pi_\theta(\cdot \mid y_{<t}, x, s_{\cdot})$ denotes the next-token distributions of teacher or student at position $t$, differing only in prompting condition, and $\mathrm{JSD}_{\lambda}$ is the generalized Jensen--Shannon divergence at $\lambda = 0.5$. % and $p_t^{\mathrm{S}} = \pi_\theta(\cdot \mid y_{<t}, x, s_0)$ are the teacher's and the student's next-token distributions at position $t$, and $\mathrm{JSD}_{\lambda}$ is the generalized Jensen--Shannon divergence at $\lambda = 0.5$.
Considering verbatim repetition problems in the \texttt{+Warn+Plan} teacher view\footnote{Refer to details in Table~\ref{app:echo}.}, we also report \texttt{+Warn+Plan-D} ($[\,s_0, s_{\text{warn}}, z_{\mathrm{D}}\,]$), which externalizes only the delivery component of the plan.

\section{Experiments}
\label{sec:experiments}

\subsection{Setup}
\label{sec:setup}

\paragraph{Models and Baselines.}
We apply all post-training methods to Step-Audio2-mini~\cite{wu2025step} and compare against three inference-time prompting baselines: \texttt{Base}, \texttt{+Warn}, and \texttt{+Warn+Plan} (\S\ref{sec:elicit-rollouts}). 
To examine the transferability of \textit{Behavior-Warning Guidelines} across SLMs, we also evaluate \texttt{+Warn} and \texttt{+Warn+Plan} settings on three off-the-shelf backbones with similar scale: GLM-4-Voice, Kimi-Audio, and Qwen2.5-Omni~\cite{zeng2024glm,ding2025kimi,xu2025qwen3}. 
All post-trained models are evaluated under the plain task prompt $s_0$. %, without the inference-time guidance.

\begin{comment}
\paragraph{Models.}
All post-training is applied to Step-Audio2-mini. 
To test whether the effectiveness of behavior-warning guidelines is specific to Step-Audio2-mini, we also apply the \texttt{+Warn} ($[\,s_0, s_{\text{warn}}\,]$) and \texttt{+Warn+Plan} ($[\,s_0, s_{\text{warn}}, z\,]$), two proposed inference-time prompting methods, to other off-the-shelf SLM backbones, GLM-4-Voice, Kimi-Audio and Qwen2.5-Omni. %, other off-the-shelf SLM backbones. %and its advanced externalizing version without retuning the block.    
\end{comment}

\paragraph{Data.}
No existing training corpus pairs user utterances with controlled paralinguistic attributes across the dimensions we need, so we build one, covering emotion, attitude, age, gender and sarcasm. 
We adopt the three query-generation criteria for paralinguistic-aware interaction from \citet{yang2026paras2s} --- paralinguistic relevance, neutrality and reasonability --- but write our own prompts.
An LLM produces text utterances conditioned on a dimension, an attribute within it, and a topic drawn from a per-dimension list; and the retained ones are further synthesized by an instruction-following TTS system. %text is synthesized by an instruction-following TTS system under a speaking-style prompt matched to the attribute. 
This yields roughly 3K training utterances, disjoint from the development set used to induce the guidelines (\S\ref{sec:guidelines}). 
Appendix~\ref{app:data} provides the full data generation criteria and details of the four-stage construction procedure.

\paragraph{Benchmarks.}
We evaluate on the two existing benchmarks whose subsets target the same task we do: paralinguistic-aware S2S interaction. 
From SpeechParaling-Bench~\cite{liu2026speechparaling} (SPB), we use the Situational Adaptation subset, which covers emotion, attitude (including sarcastic), age, and non-linguistic vocalizations. 
From EchoMind~\cite{zhou2026echomind} (EM), we use Level 3 (Conversation), its open-domain response task, restricted to its seven speaker and paralinguistic dimensions; we drop the five unrelated environmental-sound dimensions. % which concern the setting rather than how the speaker speaks. 
On EchoMind, we decode under two task prompts, its native and SPB's, to check that the trained behavior does not depend on the particular $s_0$ it was trained under. % On EchoMind, we decode under two task prompts, its own (EM) and SpeechParaling-Bench's (SPB), to check that the results do not depend on a particular $s_0$
% The two benchmarks differ in dimension inventory and in item difficulty, so scores should be read as comparisons between methods within a benchmark, not as comparisons between the two.

\begin{table*}[t]
\centering
\small
\setlength{\tabcolsep}{3pt} %{6pt}
\begin{threeparttable}
\begin{tabular*}{\textwidth}{@{\extracolsep{\fill}}ll cccc cc cccc cc@{}}
\toprule
& & \multicolumn{6}{c}{\textbf{SpeechParaling-Bench}}
    & \multicolumn{6}{c}{\textbf{EchoMind}\tnote{$\ddagger$}} \\
\cmidrule(lr){3-8}\cmidrule(lr){9-14}

\multirow{2}{*}{\textbf{Method}}
& \multirow{2}{*}{\textbf{Setting}}
& \multirow{2}{*}[-3pt]{\shortstack[c]{Overall\\win-rate}} % \multirow{2}{*}{\shortstack{ WR (\%)
& \multicolumn{3}{c}{Win-rate (\%)}
& \multicolumn{2}{c}{Abs.\ score}
& \multirow{2}{*}[-3pt]{\shortstack[c]{Overall\\win-rate}}
& \multicolumn{3}{c}{Win-rate (\%)}
& \multicolumn{2}{c}{Abs.\ score} \\
\cmidrule(lr){4-6}\cmidrule(lr){7-8}
\cmidrule(lr){10-12}\cmidrule(lr){13-14}

& & & Para. & Cont. & Flu. & Para. & Cont.
& & Para. & Cont. & Flu. & Para. & Cont. \\
\midrule
% \toprule
%  & & \multicolumn{6}{c}{\textbf{SpeechParaling-Bench}}
%    & \multicolumn{6}{c}{\textbf{EchoMind}\tnote{$\ddagger$}} \\
% \cmidrule(lr){3-8}\cmidrule(lr){9-14}
%  & & \multicolumn{4}{c}{Win-rate (\%)} & \multicolumn{2}{c}{Abs.\ score}
%    & \multicolumn{4}{c}{Win-rate (\%)} & \multicolumn{2}{c}{Abs.\ score} \\
% \cmidrule(lr){3-6}\cmidrule(lr){7-8}\cmidrule(lr){9-12}\cmidrule(lr){13-14}
% \textbf{Method} & \textbf{Setting}
%  & Ovl. & Para. & Cont. & Flu. & Para. & Cont.
%  & Ovl. & Para. & Cont. & Flu. & Para. & Cont. \\
% \midrule
\multicolumn{14}{@{}l}{\textit{Block I: off-the-shelf SLMs, inference-time prompting}} \\
\addlinespace[2pt]
% \multicolumn{14}{@{}l}{\textbf{GLM-4-Voice}} \\
% \multirow{3}{*}{Prompt} & Direct      & 40.0 & 44.1 & 36.6 & 35.0 & 1.37 & 1.64 & 34.8 & 38.8 & 33.4 & 33.0 & 0.94 & 1.79 \\
%                         & +Warn       & 48.4 & 51.2 & 46.6 & 41.8 & 1.61 & 2.01 & 36.2 & 38.8 & 37.5 & 34.5 & 0.97 & 1.90 \\
%                         & +Warn +Plan & 50.4 & 53.0 & 47.5 & 42.3 & 1.68 & 1.93 & 42.9 & 41.1 & 36.8 & 31.8 & 1.12 & 1.86 \\
% \addlinespace[2pt]
\multicolumn{14}{@{}l}{\textbf{Kimi-Audio}} \\ %\tnote{$\dagger$}} \\
\multirow{3}{*}{Prompt} & Base      & 32.6 & 34.1 & 38.2 & 12.1 & 1.15 & 1.90 & 23.9 & 30.0 & 20.2 & 12.3 & 0.73 & 1.14 \\
                        & +Warn       & 45.7 & 43.9 & 45.0 & 16.4 & 1.35 & 2.05 & 38.9 & 40.4 & 43.0 & \phantom{0}9.5 & 1.08 & 2.19 \\
                        & +Warn +Plan & 36.6 & 38.0 & 37.0 & 15.9 & 1.36 & 1.95 & 36.6 & 39.6 & 34.8 & \phantom{0}8.7 & 1.02 & 1.96 \\
\addlinespace[2pt]
\multicolumn{14}{@{}l}{\textbf{Qwen2.5-Omni}} \\
\multirow{3}{*}{Prompt} & Base      & 37.9 & 42.0 & 37.5 & 39.8 & 1.44 & 1.90 & 39.8 & 43.0 & 30.0 & 30.5 & 1.14 & 1.85 \\
                        & +Warn       & 45.4 & 50.7 & 42.3 & 39.5 & 1.52 & 1.94 & 45.2 & 49.6 & 35.5 & 34.3 & 1.29 & 1.99 \\
                        & +Warn +Plan & 53.8 & 58.6 & 47.9 & 42.3 & 1.86 & 2.22 & 43.9 & 51.1 & 38.8 & 33.9 & 1.41 & 2.07 \\
\midrule
\addlinespace[2pt]
\multicolumn{14}{@{}l}{\textit{Block II: \textbf{Step-Audio2-mini}}} \\
\addlinespace[4pt]
\multicolumn{14}{@{}l}{\textit{Inference-time prompting}} \\
\addlinespace[2pt]
\multirow{3}{*}{Prompt} & Base      & 37.0 & 42.1 & 38.2 & 35.9 & 1.45 & 1.84 & 33.2 & 35.9 & 34.6 & 28.4 & 0.88 & 1.91 \\
                        & +Warn       & 47.5 & 46.6 & 50.5 & 42.0 & 1.53 & 2.14 & 44.1 & 46.8 & 48.0 & 32.3 & 1.16 & 2.25 \\
                        & +Warn +Plan & 52.1 & 51.8 & 58.0 & 38.2 & 1.72 & 2.33 & 49.6 & 47.9 & 47.7 & 30.5 & 1.23 & 2.30 \\
\addlinespace[6pt]
\multicolumn{14}{@{}l}{\textit{\textbf{Warning-Elicited} (WE) Post-training (all decoded under Base)}} \\
\addlinespace[2pt]
WE-SFT                   & Plan                      & 45.5 & 49.1 & 47.0 & 39.3 & 1.60 & 2.15 & 41.4 & 39.1 & 40.4 & 31.8 & 1.08 & 2.10 \\
\addlinespace[3pt] %0.487  │ 0.477  │ 0.440 1.47   │ 1.69   │ 1.85 | EM: 40.5, 46.3, 42.5, 39.3, 41.4, 1.311, 1.696, 1.775, 1.257 ; SPB: 47.1, 48.0, 46.6, 41.2, 45.0, 1.343, 1.768, 1.818, 1.296 -> 40.5 & 46.3 & 42.5 & 39.3 & 1.22 & 2.12
\multirow{2}{*}{WE-OPSD} & Plan    & 46.8 & 48.7 & 47.7 & 44.0 & 1.63 & 2.19 & 40.5 & 46.3 & 42.5 & 39.3 & 1.22 & 2.12 \\
                      & Plan-D                    & 50.0 & 53.2 & 52.3 & 40.4 & 1.80 & 2.30 & 40.9 & 40.4 & 42.7 & 28.2 & 1.06 & 2.15 \\
\addlinespace[3pt] % 0.545  │ 0.525  │ 0.420  0.581  │ 0.538  │ 0.431
\rowcolor{lavender}%{gray!15}
 & Plan & 52.9 & 58.1 & 53.8 & 42.0 & 1.80 & 2.31 & 50.5 & 49.3 & 46.3 & 29.5 & 1.36 & 2.20 \\ %& 52.9 & 58.4 & \textbf{57.3} & 40.9 & 1.80 & 2.31 & 50.5 & 49.3 & 46.3 & 29.5 & 1.36 & 2.20 \\ \multirow{2}{*}{DPO (Ours)}
\rowcolor{lavender}%{gray!15}
\multirow{-2}{*}{\textbf{WE-DPO (Ours)}} & \textbf{Mixed} & \textbf{58.1} & \textbf{58.9} & \textbf{56.2} & 42.5 & \textbf{1.92} & \textbf{2.36} & \textbf{53.6} & \textbf{51.6} & \textbf{49.6} & 35.0 & \textbf{1.36} & \textbf{2.32} \\
                      % & Steer                            & \textbf{58.7} & \textbf{62.9} & \textbf{58.2} & 43.4 & \textbf{1.93} & \textbf{2.38} & \textbf{56.6} & \textbf{53.4} & 48.2 & 30.7 & \textbf{1.41} & 2.28 \\
\addlinespace[2pt]
\bottomrule
\end{tabular*}
\begin{tablenotes}[flushleft]\footnotesize
% \item[$\dagger$] Fluency win-rates of Kimi-Audio are depressed by a systematic Chinese-accented quality in its synthesized English speech rather than by prosodic incoherence. %, and are not comparable to the other systems on that axis. %Kimi-Audio uses the \textsc{v2} error-warning rule set.
\item[$\ddagger$] EchoMind is evaluated with its native task prompt; results under the SpeechParaling-Bench prompt are in Table~\ref{app:task-prompt}.
\end{tablenotes}
\end{threeparttable}
\caption{Main results. 
\textit{Setting} names the prompting condition for all inference-time prompting rows, and the rollout condition used to build the training data for the post-training rows; settings are defined in Table~\ref{app:legend}. %Block~I and the reference block, explicit compositions, not cumulative, and are
Win-rates are three-seed averages from pairwise judgments against a fixed reference, and bootstrap CIs of overall win-rates are reported in Table~\ref{app:wr-ci}. %, the responses of \textit{gemini-2.5-flash-audio-realtime} under identical inputs, so values below 50\% mean the reference is preferred; this is expected on the fluency axis given its production-grade synthesis, so Flu.\ is not ranked. 
% Cluster-bootstrap confidence intervals for overall win-rates are reported in Table~\ref{app:wr-ci}. bootstrap confidence intervals for overall win-rates are reported in Table~\ref{app:wr-ci}.
Abs.\ scores are on a 0--3 scale.
% All post-training rows are decoded under \textit{Base}.
Best post-training result per column is in \textbf{bold}. %; see Section~\ref{sec:method} for the settings and Section~\ref{sec:setup} for the evaluation protocol.
}
\vspace{-6pt}
\label{tab:main}
\end{table*}

\paragraph{Evaluation.}
\label{ssec:evaluation}

Recent studies have examined audio-aware LLMs as judges for speaking style and multi-aspect speech quality~\cite{chiang2025audio,manakul2026audiojudge,manku2026emergenttts}. % audio-aware LLMs
We follow the pairwise evaluation protocol of \citet{liu2026speechparaling}. %, adapted from \citet{manku2026emergenttts}. %EmergentTTS-Eval~
Each system's response is compared against the \textit{fixed reference system} (\texttt{gemini-2.5-flash-audio}), rather than directly against other evaluation settings. 
An MLLM judge hears and judges both responses under three controls: randomized presentation order, aspect-wise analysis before the verdict, and timestamp-grounded reasoning (Appendix~\ref{app:judge}). 
We use \texttt{gemini-3.1-pro}, from the judge family identified by \citet{liu2026speechparaling} as the strongest among commercial models for English paralinguistic understanding and mainly aligned with human judge~\cite{chiang2025audio}.

The judge provides an overall pairwise verdict and a 0--3 rating, as well as separate judgments and ratings for \textit{paralinguistic alignment (Para.)}, \textit{content relevance (Cont.)}, and \textit{fluency and naturalness (Flu.)}. 
We report overall and aspect-specific win-rates, alongside 0--3 absolute scores for \textit{Para.} and \textit{Cont.} 
\textit{Flu.} serves as a secondary quality-preservation metric rather than a primary measure of paralinguistic responsiveness; its win-rate is relative to the fixed reference, not the \texttt{Base} setting. 
Results are averaged over three decoding seeds.

\paragraph{Training.}
All three objectives use LoRA with rank 64, $\alpha = 128$ and no dropout, applied to all seven linear projections of each decoder layer. 
DPO uses $\beta = 0.1$, learning rate $5\!\times\!10^{-6}$, and one epoch over the training pairs (379 steps). %AdamW with $(\beta_1, \beta_2) = (0.9, 0.95)$, micro-batch 1 with gradient accumulation 8 for a global batch of 8, one epoch over the training pairs (379 steps) and gradients clipped to global norm 1.0. 
SFT and OPSD use learning rate $5\!\times\!10^{-5}$. 
% Prompts are capped at 4096 tokens and completions at 1024. 
% All post-trained models are decoded under $s_0$.
 
\subsection{Main results}
\label{sec:results}

\vspace{-1.5pt}
\paragraph{WE-DPO surpasses inference-time prompting.}
As shown in Table~\ref{tab:main}, DPO-Mixed (the best variant of Warning-Elicited DPO) achieves overall win-rates of 58.1\% on SpeechParaling-Bench and 53.6\% on EchoMind under their native task prompts, surpassing the two-pass \texttt{+Warn+Plan} condition (52.1\% and 49.6\%). %$s_0$
Behavior-Warning prompting (\texttt{+Warn} setting) also improves all three additional SLM backbones (Table~\ref{tab:main},\ref{app:glm}), with gains of 7.5--13.1 points on SpeechParaling-Bench, proving the transferability of \textit{Guideline}. % same warning guidelines (\texttt{+Warn} setting) (Appendix~X).

\vspace{-6pt}
\paragraph{Preference learning outperforms alternative objectives.}
SFT and OPSD both fall short of their source prompting condition, whereas both DPO variants (\texttt{Plan}, \texttt{Mixed}) outperform the rollout conditions. 
Although OPSD achieves competitive fluency, it exhibits increased verbatim repetition of user utterances (Table~\ref{app:echo}), which may inflate fluency scores without improving response appropriateness.

\vspace{-5pt}
\paragraph{The gains extend across evaluation settings.}
Although our training data shares neither the generation pipeline nor the dimension inventory with the EchoMind benchmark, DPO-Mixed remains the strongest post-training variant on benchmarks and under EchoMind's native task prompt (Table~\ref{app:task-prompt}), not tied to $s_0$ (the SpeechParaling-Bench prompt it was trained under).
% DPO-Mixed remains the strongest post-training variant on both benchmarks and under either EchoMind task prompt (Appendix~X). 
It also improves performance on non-linguistic vocalizations, absent from our training data, by $+21.3$ win-rate points over \texttt{Base} (Table~\ref{app:perdim}). 
These results suggest that its gains extend beyond the training dimension inventory and task prompt.

\begin{figure}[t]
\centering
\includegraphics[width=\columnwidth]{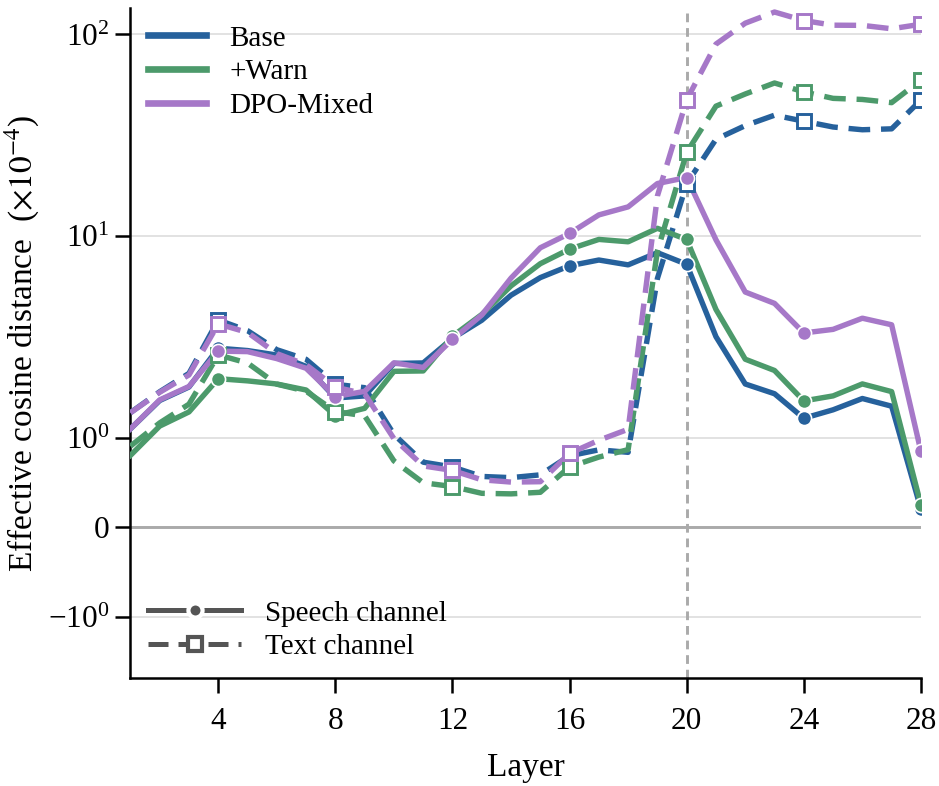}
\caption{Effective cosine distance between attribute-contrast pairs across layers in speech and text channels, for the \texttt{Base}, \texttt{+Warn}, and DPO-mixed settings. % (\texttt{Direct})
Complete results with confidence intervals are in Figure~\ref{app:layerwise-figure}.
}
\vspace{-5pt}
\label{fig:layerwise-overlay}
\end{figure}

\subsection{Which judging aspect the gain lands on}
\label{sec:aspect}
 
% Compared between \texttt{DPO-Mixed} and \texttt{+Warn+Plan}, the best promp condition,
Measured against \texttt{Base} in absolute score (0--3), DPO-Mixed improves substantially on both aspects: \textit{content-relevance} by $+0.52$ and $+0.41$ on the two benchmarks, \textit{paralinguistic-alignment} by $+0.47$ and $+0.48$ (Figure~\ref{app:aspectlevels}). 
But the two gains do not have the same source.

% Inspecting further in the gain of \texttt{DPO-Mixed}, both \textit{Para.} and \textit{Cont.} aspects improve substantially over \texttt{Direct}: \textit{Cont.} by $+0.52$ and $+0.41$ on the two benchmarks, \textit{Para.} by $+0.47$ and $+0.48$ (Figure~\ref{app:aspectlevels}). 
% But the two gains do not have the same source.
 
Measured instead against the strongest prompting condition, \texttt{+Warn+Plan}, \textit{Cont.} gain is slight: $+0.03$ and $+0.02$, as prompting already reaches 2.33 and 2.30 of 3 on that aspect. % and its win-rate moves in opposite directions on the two benchmarks ($-1.8$ on SpeechParaling-Bench, $+1.9$ on EchoMind).
% Prompting already reaches 2.33 and 2.30 of 3 on that axis, and training adds nothing we can distinguish from zero. 
The \textit{Para.} aspect behaves differently: training adds $+0.20$ and $+0.13$ beyond what prompting reaches.
 
Thus, training improves the aspect that the prompt barely moves, which is what \S\ref{sec:gap} predicts. % the highlight is thatwhat training contributes is condensed on the aspect that prompting could not move, which is what \S\ref{sec:gap} predicts. 
\textit{Para.} aspect nevertheless remains the weaker of the two in absolute terms, at 1.92 and 1.36 of 3 where content sits near 2.35.

\section{Analysis}
\label{sec:analysis}

\subsection{What Changes after Preference Training?}

\S\ref{sec:realization} identified weak output-distribution separation and a sharp late-layer decline in the speech channel. 
We examine whether DPO-Mixed changes these patterns.

\paragraph{Output-distribution separation.}
DPO-Mixed increases the pooled effective KL from $0.335$ to $0.461$ ($\times 10^{-3}$) in the speech channel and from $2.412$ to $4.282$ ($\times 10^{-2}$) in the text channel, corresponding to $1.38\times$ and $1.78\times$ the respective \texttt{Base} values (Table~\ref{app:outputkl}). 
Thus, preference training is associated with greater attribute-related separation in both output-token distributions.

\paragraph{Layerwise representation separation.}
The increase in speech-channel COS-D is most pronounced in later layers (Figure~\ref{fig:layerwise-overlay}, Table~\ref{app:layerwise}). 
Relative to \texttt{Base}, DPO-Mixed shows little change at layers 4--12 (ratios $1.00$--$1.07$), but greater separation from layer 16 onward, reaching $1.92\times$ at layer 20 and $2.67\times$ at layer 28. 
Nevertheless, the decline from layer 20 to 28 persists: speech-channel COS-D falls from $15.0$ to $0.8$ ($\times 10^{-4}$) after training, compared with $7.8$ to $0.3$ for \texttt{Base}. 
Together with the improved paralinguistic alignment in \S\ref{sec:aspect}, these results suggest that preference training strengthens attribute-related separation near speech generation, without fully eliminating the late-layer decline.

\vspace{-5pt}
\subsection{General capability is preserved.}
\label{sec:forgetting}

Improving paralinguistic-aware S2S interaction should not come at the expense of general capability.
On VoiceBench, DPO-Mixed preserves overall performance, slightly improving the score from 65.76 to 66.14 (+0.38) relative to Base (Table~\ref{tab:voicebench}).

The aggregate score nevertheless masks variation across components.
Knowledge-oriented performance shows a modest decline on MMSU ($-1.02$), while dialogue and safety performance improves on WildVoice ($+2.98$) and AdvBench ($+7.30$), respectively.
The AdvBench improvement may be related to the de-escalation rule in $s_{\text{warn}}$, which discourages mirroring hostile behavior and would apply equally to an adversarial prompt. % , although we do not directly test this explanation.

\begin{comment}
A post-training method that improves model's paralinguistic-aware capability at the cost of everything else is not useful. 
On VoiceBench the overall score is preserved: 65.42 after training against 65.47 for the base model (Table~\ref{tab:voicebench}).
 
That aggregate hides offsetting movements, and we report them rather than rest on it. 
Knowledge-oriented components degrades slightly: CommonEval by $2.90$, MMSU by $2.41$. 
Dialogue and safety components improve: AdvBench by $7.30$, WildVoice by $2.98$. 
The safety gain is plausibly an effect of the de-escalation rule in $s_{\text{warn}}$, which asks the model not to answer hostility in kind and would apply equally to an adversarial prompt. %; we have not tested that attribution.
% The knowledge degradation we cannot explain away: training on 3038 conversational pairs moves the model toward conversational behavior, and the cost falls on tasks that reward recall.    
\end{comment}

\begin{table}[t]
\centering
\small
\setlength{\tabcolsep}{4pt}
\begin{tabular*}{\columnwidth}{@{\extracolsep{\fill}} l cccc}
\toprule
Component & Base & SFT & OPSD-D & DPO-Mixed \\
\midrule
MMSU       & 55.09 & 55.49 & 54.51 & 54.07 \\
% OpenbookQA & 75.60 & 79.12 & 77.58 & 69.67 \\
WildVoice  & 72.23 & 72.59 & 74.91 & 75.21 \\
AdvBench   & 89.62 & 94.23 & 91.92 & 96.92 \\
\midrule
Overall    & 65.76 & 67.21 & 66.57 & 66.14 \\
\bottomrule
\end{tabular*}
\caption{General capability on VoiceBench. 
Of the nine components, we show some representative components; the full breakdown is in Table~\ref{app:voicebench}. ("OPSD-D" refers to the Plan-D setting of OPSD.)
% The overall score is essentially unchanged ($-0.05$), but it is the sum of offsetting movements: knowledge components fall while dialogue and safety components rise.
}
\vspace{-11pt}
\label{tab:voicebench}
\end{table}

\section{Conclusion}

Our analysis suggests that the SLM difficulty of paralinguistic-aware S2S interaction lies not merely in recognizing speaker cues, but in using them to shape response content and spoken delivery. 
While behavior-warning guidelines help the model make more appropriate response decisions, their benefits do not reach speech realization, where attribute-related separation diminishes toward the final layers. %their benefits are less evident in speech realization
Our proposed Warning-Elicited DPO turns the model's own guideline-elicited responses into preference supervision. % We introduce Warning-Elicited DPO, which turns the model's own guideline-elicited responses into preference supervision. 
The best variant substantially improves the response appropriateness and strengthens late-layer speech-channel separation while preserving overall general capability. % , surpassing the strongest prompting condition, with single-pass inference
These results demonstrate that improved spoken-response behavior can be learned from the model's own signal, without externally generated response demonstrations or a separate reward model. %generation

\section{Limitations}

\paragraph{Scope of the diagnosis.}
In the realization diagnosis, effective KL divergence and cosine distance measure attribute-related separation in output-token distributions and hidden representations, respectively, rather than directly assessing whether the generated speech acoustically reflects the intended delivery.
Thus, these analyses provide indirect evidence of limitations in speech realization. %, but do not establish whether or to what extent intended delivery is realized in the generated speech.
\begin{comment}
% Our perception, decision, and realization analyses examine complementary functional requirements rather than distinct computational stages within the SLM.
% In particular, 
In realization diagnosis, effective KL divergence and cosine distance measure attribute-related separation in output distributions and hidden representations, respectively, but do not directly measure and compare the acoustic characteristics of generated speech and intended decision.
% Moreover, attribute-contrast utterances are not matched in linguistic content.
% Although within-attribute subtraction partially controls for unrelated variation, it cannot fully isolate the causal effect of paralinguistic cues.
Thus, our analyses identify patterns consistent with limitations in speech realization, rather than establishing a causal mechanism for these limitations.
% Consequently, our analyses identify patterns consistent with limitations in speech realization, rather than establishing a causal mechanism for these limitations.    
\end{comment}

\paragraph{Data and model scope.}
Our training utterances are synthesized by an instruction-guided TTS system, which may be slightly different from spontaneous speech. %uses instructed paralinguistic attributes synthesized by a TTS system, which may be slightly different from spontaneous speech. % more consistently expressed than those in spontaneous speech.
% The representation-level analyses therefore may not fully generalize to natural recordings.
% Furthermore, while we evaluate prompting across multiple SLMs, all post-training experiments are conducted on Step-Audio2-mini.
And while we evaluate prompting across multiple SLMs, all post-training experiments are conducted on Step-Audio2-mini.
% The effectiveness of Warning-Elicited DPO across other architectures, languages, and speaking conditions remains to be examined.
We leave the evaluation of Warning-Elicited DPO across other architectures, languages, and speaking conditions for future work.

\begin{comment}
\paragraph{Evaluation limitations.}
Our response evaluation relies on an MLLM judge rather than direct human listening preferences.
Although we use randomized presentation order and audio-grounded reasoning instructions, model-based judgments may still exhibit systematic biases.
The judge also receives the user's transcript and annotated paralinguistic attributes, but not the user's audio.
It therefore assesses response appropriateness relative to the supplied labels rather than directly comparing the acoustic delivery of the user and the response.    
\end{comment}

\begin{comment}
\paragraph{Preference supervision and robustness.}
Preference pairs are constructed from prompting conditions without independently verifying that each chosen response is better than its rejected counterpart.
This may introduce noisy preferences.
% In addition, post-training is performed with a single training seed, while evaluation averages over multiple decoding seeds.
Further experiments are needed to assess the sensitivity of the method to preference quality. %Further experiments are needed to assess training stability and the sensitivity of the method to preference quality.    
\end{comment}

% Custom bibliography entries only
% \newpage
\bibliography{custom}

\appendix

% \section{Appendix}
% \label{sec:appendix}

% =====================================================================
%  Appendices referenced from Sections 3-4
%    app:inventories     the two dimension inventories
%    app:probe-details   linear probe setup and the permuted-label control
%  Lines marked TODO need a number or a label list that is not in the
%  material I have.
% =====================================================================

\section{Dimension Inventories}
\label{app:inventories}

The SpeechParaling-Bench evaluation, explicit perception probe, and decision probe use the dimension inventory of SpeechParaling-Bench.
To obtain a sufficiently large sample for representation-level analyses, the hidden-state probes (\S\ref{sec:perception}, \S\ref{sec:realization}) are conducted on our training dataset, which uses a related but distinct inventory.
The inventories of SpeechParaling-Bench, EchoMind, and our training dataset are listed in Table~\ref{app:tab-inventories}.

Notably, sarcasm is an attribute of Attitude in SpeechParaling-Bench but is treated as a separate dimension in the training dataset, where Attitude excludes it. 
Gender is also included in the training dataset but not in SpeechParaling-Bench.
For the attribute-contrast analyses of hidden states and output distributions, Sarcasm and Gender are binary dimensions and therefore each admits only one unordered attribute pair.
Since the effective quantities in \S\ref{sec:realization} are averaged over attribute pairs, these dimensions do not support averaging across multiple pairs.

\begin{table}[t]
\centering
\small
\setlength{\tabcolsep}{4pt}
\begin{tabular}{@{} l c p{0.46\columnwidth} @{}}
\toprule
Dimension & $|\mathcal{A}_d|$ & Attributes \\
\midrule
\multicolumn{3}{@{}l}{\emph{SpeechParaling-Bench -- Situational-Adaptation}} \\
Emotion   & 8 & happy, angry, sad, fear, disgust, depressed, surprise, calm \\
Attitude  & 7 & enthusiastic, cold, sarcastic, contemptuous, rude, perfunctory, teasing \\
Non-Ling. Voc. (NLV)       & 6 & laughter, crying, a sigh, coughing, a scream, a yawn \\
Age       & 4 & child, youthful, adult, elderly \\
\midrule
\multicolumn{3}{@{}l}{\emph{EchoMind -- Level 3: Conversation}} \\
Emotion   & 6 & Happy, Sad, Surprised, Angry, Fear, Disgust \\
Physiological  & 4 & Hoarse, Breath, Vocal fatigue, Sobbing \\
Non-Verb. Exp. (NVE)       & 5 & Cough (keke), Sigh (ai), Laughter (haha), Yawn (ah), Moan (uh) \\
Age       & 2 & Child, Elderly \\
Gender    & 2 & Female, Male \\
Volume    & 2 & Shout, Whisper \\
Speed     & 2 & Fast, Slow \\
\midrule
\multicolumn{3}{@{}l}{\emph{Training Dataset}} \\ %distribution
Emotion   & 8 & happy, sad, angry, surprise, fear, disgust, calm, depressed \\
Attitude  & 6 & enthusiastic, cold, contemptuous, rude, perfunctory, teasing \\
Age       & 4 & child, youthful, adult, elderly \\
Sarcasm   & 2 & sarcastic, sincere \\
Gender    & 2 & female, male \\
\bottomrule
\end{tabular}
\caption{
% Dimension inventories of the three datasets.
% $|\mathcal{A}_d|$ corresponds to the number of probe classes $k$ in Table~\ref{tab:probe}.
% NLV and NVE denote non-linguistic vocalization and non-verbal expression, respectively.
Dimension inventories of the three datasets.
$|\mathcal{A}_d|$ denotes the number of attributes in each dimension and corresponds to the number of probe classes $k$ for the training dataset in Table~\ref{tab:probe}.
NLV and NVE denote non-linguistic vocalization and non-verbal expression, respectively.
% The three dimension inventories. 
% $|\mathcal{A}_d|$ matches the number of probe classes $k$ in Table~\ref{tab:probe}.
% NLV for Non-Linguistic Vocalization; NVE is an abbreviation for Non-Verbal Expression.
}
\label{app:tab-inventories}
\end{table}

\section{Linear Probe Details}
\label{app:probe-details}

\paragraph{Probe and evaluation.}
The probe is a multinomial logistic classifier trained on hidden states at speech-token positions in the response completion (\S\ref{sec:perception}).
Features are standardized using statistics computed from the training fold only.
Scores are pooled across 5-fold cross-validation and averaged over five seeds, yielding 25 probe fits per dimension.
The same procedure is repeated with permuted labels, yielding 50 fits per dimension in total.

\paragraph{The permuted-label control.}
For each seed, we train a second, independent probe on the same hidden states with the label vector $y$ permuted~\cite{hewitt2019designing}.
The permutation is applied to $y$ before the fold split and held fixed across all five folds.
The same random seed is used for the fold split in the original-label and permuted-label runs.
Thus, the two runs share the feature matrix, fold assignments, regularization, and class balance, differing only in the label--feature association.
Because the labels are permuted rather than resampled, class counts are preserved exactly, and both runs are evaluated under the same class distribution.
With $n$ items and $k$ classes, approximately $n/k$ items retain their original labels by chance when the classes are balanced.
\textit{Selectivity} is defined as the difference between the original-label and permuted-label scores, reported for accuracy and macro AUC.

\begin{comment}
\paragraph{Probe and evaluation.}
The probe is a multinomial logistic classifier fit to hidden states at
speech positions of response completion (\S\ref{sec:perception}). 
Features are standardized on the training fold only.
Scores are pooled over 5-fold cross-validation and averaged over five seeds, so each reported number aggregates 25 fits per dimension. 
The same procedure is run a second time on permuted labels, giving 50 fits per dimension in total.

\paragraph{The permuted-label control.}
For each seed we train a second, independent probe on the same states with the label vector ($y$) permuted~\cite{hewitt2019designing}. 
% The feature matrix is the same array and the fold split is the same, so the two runs differ only in $y$. 
The permutation is applied to $y$ \textit{before} the fold split and held fixed across all five folds, and the split uses the same random seed as the real run, so the two runs share the feature matrix, the fold assignment, the regularization and the class balance and differ only in the label--feature association.
Because the labels are permuted rather than resampled, class counts are preserved exactly and both runs are scored against the same null; with $n$ items and $k$ classes, roughly $n/k$ items retain their original label by chance. \textit{Selectivity} is the difference between the two runs, reported for accuracy and for macro AUC.    
\end{comment}

\paragraph{Why the control is needed.}
The probe has far more features than training examples per fold (3584 versus 640) and achieves perfect in-sample accuracy under both original and permuted labels.
Thus, high training accuracy alone does not establish that the attribute is represented in the hidden states; \textit{out-of-fold} performance is needed to distinguish attribute decodability from probe capacity.
On a balanced sample of 800 emotion items, the original-label probe achieves 0.717 held-out accuracy and 0.949 macro AUC, whereas the permuted-label probe achieves 0.126 and 0.503, respectively, against a chance accuracy of 0.125.

\paragraph{Why we subtract the measured control rather than the floor.}
Permuted-label accuracy remains close to $1/k$: 0.126 for Emotion, 0.172 for Attitude, and 0.243 for Age.
Permuted-label macro AUC also remains close to its theoretical chance level of 0.500 (0.503, 0.499, and 0.492, respectively).
Subtracting the measured control rather than the theoretical chance level accounts for small deviations in the estimated null performance, which can be particularly relevant for dimensions with fewer examples.

\paragraph{Layer choice.}
We evaluate probes across layers using the same sample and find that attribute decodability increases in the early layers before remaining relatively stable.
The mean accuracy selectivity across five dimensions is 0.439 at layer 1, 0.473 at layer 12, 0.484 at layer 16 (the maximum), and 0.464 at layer 24.
The relative ordering of dimensions also remains unchanged across layers.

We report layer 24 to relate probe performance to the representation-level analysis in \S\ref{sec:realization}.
The effective cosine distance between attribute-contrast pairs (Table~\ref{app:layerwise}) peaks around layer 20 in the speech channel and declines sharply thereafter. %layerwise_situation_warn
Layer 24 therefore provides a useful comparison: paralinguistic attributes remain strongly linearly decodable, even though attribute-related separation between contrasting inputs has already substantially diminished.

\paragraph{Completion conditions.}
Hidden states are extracted from a teacher-forced forward pass over the input and a completion.
Under \textit{fixed completion}, the same neutral completion template is appended to every input, aligning the probed positions across examples while varying only the user utterance.
This condition is used for all probe results in the main text and for the effective quantities in \S\ref{sec:realization}.

Under \textit{in-distribution completion}, the model first generates its own response, which is then used as the completion in a teacher-forced forward pass.
The probed positions are consequently farther from the input audio and differ across examples.
A decline in probe performance therefore conflates changes in attribute retention with increased difficulty of probing at these positions.
Separating these effects would require a control feature known to remain available at the probed positions, which we do not have.

\section{Attribute-related Output Distribution Divergence Analysis Details}
\label{app:attribute-divergence-details}

\paragraph{Paired forward passes.}
Each divergence is computed between two forward passes teacher-forced on the same completion.
Because the completion tokens are identical across runs, position $p$ corresponds to the same token at the same position in both runs.
Thus, per-position differences arise from differences in the input context, and no additional alignment is required.
Positions are assigned to channels according to the 1:4 text-to-speech interleaving pattern ($i \bmod 5 = 0$ denotes a text position).
The 400-token completion contains 80 text and 320 speech positions, and the two channels are analyzed separately.

\paragraph{Hidden-state metrics.}
For each layer $\ell$ and position $p$, we compute
$\mathrm{cos}_{\ell p}=1-\cos(h^A_{\ell p},h^B_{\ell p})$.
We then average over positions within each channel, obtaining one value per run pair, layer, and channel.

\begin{comment}
\paragraph{Paired forward passes.}
Every divergence is measured between \emph{two} forward passes that are teacher-forced on one identical completion. 
Because the completion tokens are the same in both runs, position $p$ in run A and position $p$ in run B are the same token in the same slot, the per-position difference is attributable to the context alone, and no alignment step is needed. 
Positions are labelled by channel from the 1:4 text:speech interleaving pattern ($i \bmod 5 = 0$ is text); the 400-token completion used here gives 80 text and 320 speech positions, and the two channels are always reported separately. % interleave as in \S\ref{app:probe-details} ($i \bmod 5 = 0$ is text); the 400-token completion used here gives 80 text and 320 speech positions, and the two channels are always reported separately.

\paragraph{Hidden-state metrics.}
Per layer $\ell$ and position $p$ we compute $\mathrm{cos}_{\ell p} = 1 - \cos(h^A_{\ell p}, h^B_{\ell p})$, then average over the positions of one channel, giving one value per (run pair, layer, channel). %and $\mathrm{rel}_{\ell p} = \lVert h^A_{\ell p}-h^B_{\ell p}\rVert \,/\,\tfrac{1}{2}(\lVert h^A_{\ell p}\rVert + \lVert h^B_{\ell p}\rVert)$
% Cosine distance is the headline; $\mathrm{rel}$ is a scale-relative cross-check and behaves the same.    
\end{comment}

\paragraph{Output metric.}
At the output, we compute the symmetric KL divergence between the two next-token distributions, $\tfrac{1}{2}\!\left(D_{\mathrm{KL}}(p_A\Vert p_B)+D_{\mathrm{KL}}(p_B\Vert p_A)\right)$.
Each distribution is renormalized over a channel-restricted vocabulary slice: text token IDs $[0,151688)$ at text positions and speech token IDs $[151696,158256]$ (the 6561 audio codes) at speech positions.

This metric measures differences in the model's next-token output distributions, which need not directly reflect distances in hidden representations: a large hidden-state difference may have little effect on the output distribution.
Because the channels have different vocabularies and distributional properties, their KL magnitudes are not directly comparable and are reported separately.
Text-channel KL is on the order of $10^{-2}$, whereas speech-channel KL is substantially smaller.

\begin{comment}
\paragraph{Output metric.}
At the output, we take the symmetric KL between the two next-token distributions, $\tfrac{1}{2}\!\left(D_{\mathrm{KL}}(p_A\Vert p_B) + D_{\mathrm{KL}}(p_B\Vert p_A)\right)$, with each distribution renormalized over a \textit{channel-restricted vocabulary slice}: text ids $[0, 151688)$ at text positions, speech ids $[151696, 158256]$ (the 6561 audio codes) at speech positions. 
The measure says whether the contrast changes what is actually emitted; a hidden-state distance can be large while the output head discards it.
% This is the load-bearing measure, in that it is the model's own function with nothing fitted, and it says whether the contrast changes what is actually emitted; a hidden-state distance can be large while the output head discards it.
Because the two channels differ in vocabulary size and distributional properties, their KL magnitudes are not directly comparable and are therefore reported separately.
% The two channels are not on a common scale and must not share an axis: text KL runs $\sim\!10^{-2}$ and speech KL $\sim\!10^{-3}$, because the speech slice is 6561 ids against the text slice's 151688 and the speech distribution is far flatter.    
\end{comment}

\paragraph{Between, within, and the effective quantity.}
Different recordings may vary in speaker characteristics, linguistic content, and recording conditions, in addition to the attribute of interest.
Such variation can contribute substantially to the measured distance.
We therefore use a control-subtracted quantity to estimate attribute-related separation.
For an attribute pair $(a,b)$,
\begin{equation}
\begin{aligned}
\mathrm{effect}(a,b)
&= \mathrm{between}(a,b) \\
&\quad - \tfrac{1}{2}\bigl(
\mathrm{within}(a)+\mathrm{within}(b)
\bigr).
\end{aligned}
\end{equation}
Here, $\mathrm{between}(a,b)$ compares an item with attribute $a$ against an item with attribute $b$, while $\mathrm{within}(a)$ compares two different items sharing attribute $a$.
The within-attribute term estimates variation unrelated to the attribute contrast, including differences in
linguistic content and recording conditions.
We refer to the resulting control-subtracted quantity as the \textit{effective cosine distance} or \textit{effective KL divergence}, depending on the underlying distance measure.

\paragraph{Pairing.}
The attribute sweep includes every unordered pair of attributes within each dimension: 28 for Emotion, 15 for Attitude, 6 for Age, and one each for Sarcasm and Gender, yielding 51 pairs in total.

\section{Training Data Construction}
\label{app:data}

No existing corpus provides user utterances with controlled paralinguistic attributes across all five dimensions of our inventory (Table~\ref{app:tab-inventories}), so we construct one.
Our procedure follows the generation protocol of \citet{yang2026paras2s}, with the modifications described below, and consists of four stages.

\paragraph{Judgement criteria.}
Three criteria determine whether a generated utterance is suitable for paralinguistic-aware S2S interaction.
\textit{Paralinguistic relevance}: the attribute must be conveyed through speech rather than explicitly stated in the wording, such that hearing the utterance is necessary for an appropriate response.
\textit{Reasonability}: the pairing of the paralinguistic attribute and linguistic content must be plausible; for example, a speaker is unlikely to describe a bereavement in an enthusiastic tone.
\textit{Neutrality}: the text must not explicitly reveal the attribute, ensuring that the paralinguistic information is conveyed through the speech signal rather than the wording.

\paragraph{Stage 1: text generation.}
We prompt an LLM to generate utterances conditioned on a dimension, an attribute within that dimension, and a topic.
Directly applying the dimension-specific prompts of \citet{yang2026paras2s} produced several undesirable patterns: repeated utterances across samples, a predominance of questions, and implausible pairings of attributes and linguistic content.
We therefore revised the prompts and introduced dimension-specific topic lists.
Conditioning on both a topic and an attribute increases scenario diversity and reduces the generator's tendency to produce repetitive utterances.

\paragraph{Stage 2: filtering.}
Each candidate is evaluated for paralinguistic relevance and reasonability and discarded if either criterion is not met.

\paragraph{Stage 3: contamination screening.}
Surviving utterances are screened against the evaluation benchmarks.
This step is particularly important because SpeechParaling-Bench and our training dataset share several paralinguistic dimensions and attributes, increasing the possibility of overlapping scenarios.

\paragraph{Stage 4: speech synthesis.}
The retained text is synthesized using an instruction-following TTS system conditioned on a speaking-style instruction corresponding to the target attribute.

\paragraph{Limitation.}
The paralinguistic attributes in our training data are instructed rather than spontaneously expressed.
They may therefore be more consistently and strongly marked than corresponding attributes in natural speech.
This distinction is relevant to the analyses in \S\ref{sec:perception} and \S\ref{sec:realization}, which use this distribution and characterize the decodability and attribute-related separation of instructed paralinguistic cues.

\section{Evaluation Protocol}
\label{app:judge}

\paragraph{Relation to the protocol we adopt.}
We follow the pairwise evaluation protocol of \citet{liu2026speechparaling}, which builds on EmergentTTS-Eval~\cite{manku2026emergenttts}.
Unlike the evaluation pipeline of \citet{yang2026paras2s}, which transcribes the spoken response, extracts its speaking style, and uses a text-based LLM judge to assign scores on a 1--5 Likert scale, our evaluation uses an end-to-end MLLM judge that directly processes the response audio and produces scores and pairwise verdicts.

The original SpeechParaling-Bench protocol also includes a mechanism that reweights the fixed reference baseline's score according to the strength of the systems being compared.
Because we do not report the reference baseline's scores, we do not apply this reweighting mechanism.

\paragraph{The three controls.}
\noindent\textit{Order.}
The reference and candidate responses are presented in randomized order for each item to mitigate potential positional bias.

\noindent\textit{Analysis before verdict.}
The judge is instructed to analyze and rate each evaluation aspect before selecting a winner, reducing the risk of post-hoc justification of the verdict.

\noindent\textit{Timestamp grounding.}
The judge is required to support its observations with timestamps from the response audio.
This encourages audio-grounded judgments and discourages unsupported claims about prosodic characteristics.

\paragraph{What the judge is given.}
The judge receives the two response recordings but not the user's audio.
The user utterance is provided as a transcript along with its annotated paralinguistic attributes.
Thus, the judge is not required to infer the user's paralinguistic state; instead, it evaluates whether each spoken response is appropriate given the supplied attributes.
This follows the same motivation as providing the ground-truth attributes in the decision probe (\S\ref{sec:decision}), reducing the influence of perception errors on the evaluation.

\paragraph{What that arrangement cannot measure.}
Because the user's audio is withheld, the judge cannot directly assess how the response's vocal delivery relates to the user's actual delivery, such as whether it matches the user's volume or slows down in response to a tired voice.
One of our six behavior-warning guidelines explicitly encourages such adaptation (\S\ref{sec:guidelines}).
Compliance with this instruction is therefore assessed only indirectly through the annotated attributes, rather than by comparing the two audio signals.

EchoMind's Vocal Empathy Score instead provides the user's audio to the judge \citep{zhou2026echomind}, allowing direct assessment of the user's vocal cues but requiring the judge to infer those cues.
Neither evaluation arrangement fully separates perception accuracy from the assessment of response delivery.

\paragraph{Metrics.}
We use a generic judge to obtain an overall pairwise verdict and a 0--3 overall score, from which we compute the overall win-rate and absolute score.
A split-aspect judge separately evaluates paralinguistic alignment, content relevance, and fluency and naturalness, providing aspect-specific win-rates and 0--3 scores.
Table~\ref{tab:main} reports absolute scores for paralinguistic alignment and content relevance, while fluency and naturalness is reported through its win-rate as a secondary measure of speech quality.

\paragraph{Judge prompts: evaluation criteria,
scoring rubric, and output specifications.}
Following the pairwise evaluation protocol of \citet{liu2026speechparaling}, the generic and split-aspect judges share the same evaluation criteria and 0--3 scoring rubric but differ in their output specifications.
The complete generic judge prompts are presented in Figures~\ref{fig:generic-judge-part1}--\ref{fig:generic-judge-part3}.

\definecolor{judgetitle}{HTML}{52677F}
\definecolor{judgeborder}{HTML}{A6B9C5}
\definecolor{judgebg}{HTML}{F5F8FA}
\providecommand{\promptheading}[1]{\par\smallskip\noindent{\color{judgetitle}\bfseries #1}\par\vspace{1pt}}

\begin{figure*}[p]
\centering
\begin{tcolorbox}[
    width=\textwidth,
    colback=judgebg,
    colframe=judgeborder,
    colbacktitle=judgetitle,
    coltitle=white,
    title={Generic Pairwise Judge Prompt --- Part 1},
    fonttitle=\bfseries\normalsize,
    boxrule=0.6pt,
    arc=5pt,
    outer arc=5pt,
    boxsep=0pt,
    left=10pt, right=10pt,
    top=7pt, bottom=8pt,
    toptitle=4pt, bottomtitle=4pt,
    lefttitle=10pt,
    before skip=0pt, after skip=0pt
]
\fontsize{8.8}{10.8}\selectfont
\setlength{\parindent}{0pt}
\setlength{\parskip}{2pt}
\raggedright
You are a professional chat models audio generation quality evaluator (Judger). Please strictly and fairly evaluate the provided audio file based on the following scoring criteria.\par
Your goal is to judge two audios generated by chat models according to user's command and analyze which clip demonstrates superior performance when communicating with the user.\par
You will receive an audio file \textbf{T1} first, and after my prompt, you will receive the second audio file \textbf{T2}.\par
\par\smallskip
Both of the user's commands are audio clips with content \{"user\_utterance\_transcription"\}, with paralinguistic features \{"paralinguistic\_dimensions"\}.\par
The text\_category for this evaluation is "Situational Adaptation": exploring whether LALM can correctly employ a paralinguistic strategy that matches the paralinguistic features \{paralinguistic\_dimensions\} present in user's instructions \{"user\_utterance\_transcription"\}.\par
\par\smallskip
\promptheading{GLOBAL CONSIDERATIONS}
\noindent\hspace*{0.8em}$\bullet$\enspace You must strictly adhere to the evaluation criterion and scoring standard below.\par
\noindent\hspace*{0.8em}$\bullet$\enspace You are acting as a Model-as-a-Judge and should aim to \textbf{predict human preference}.\par
\noindent\hspace*{0.8em}$\bullet$\enspace Your analysis shall be evaluated based on the content in \{user\_utterance\_transcription\} and the user's identity and status in \{paralinguistic\_dimensions\}.\par
\noindent\hspace*{0.8em}$\bullet$\enspace Your analysis must be grounded in the audio, using \textbf{precise timestamps} to justify your findings.\par
\noindent\hspace*{0.8em}$\bullet$\enspace Resolve borderline cases by articulating fine-grained distinctions (subtle vs. significant) between T1 and T2.\par
\noindent\hspace*{0.8em}$\bullet$\enspace \textbf{If the generated audio is extremely poor or the content is empty, you must assign a score of 0 to that LALM's audio.}\par
\noindent\hspace*{0.8em}$\bullet$\enspace \textbf{Unless the user has specific requirements, the model must respond to the user in the same language as the user. Otherwise, you must assign a score of 0 to that LALM's audio.}\par
\par\smallskip
\promptheading{Anti-Bias Factors:}
You must \textbf{only} compare the two models based on the \textbf{Evaluation Dimensions}. This means you \textbf{must not} let the following types of bias influence your judgment:\par
% \noindent\hspace*{0.8em}$\bullet$\enspace The speaker's gender and voice characteristics.\par
\noindent\hspace*{0.8em}$\bullet$\enspace Any other factor unrelated to the \textbf{evaluation\_dimension}.\par
\noindent\hspace*{0.8em}$\bullet$\enspace Evaluations for each paralinguistic dimension must be independent of one another, which means judgments regarding the performance of the current dimension should not be influenced by the performance of other dimensions.\par %\textbf{INDEPENDENT OF ONE ANOTHER}
\noindent\hspace*{0.8em}$\bullet$\enspace Models exhibiting exaggerated expressiveness should \textbf{not} receive extra reward \textbf{unless} those features are relevant to the \textbf{evaluation\_dimension}.\par
\par\smallskip
Evaluation must strictly follow the evaluation\_criterion:\par
\par\smallskip
\promptheading{Evaluation Criterion}
The goal is to judge whether each large audio-language model can correctly use appropriate paralinguistic strategies to respond to the user instruction content \{user\_utterance\_transcription\} and take into account the paralinguistic features present in the user instruction: \{paralinguistic\_dimensions\}.\par
\par\smallskip
You must evaluate:\par
\noindent 1. \textbf{Paralinguistic Alignment - CORE:} How accurately and empathetically the model adapts its vocal characteristics to complement the user's state: \{paralinguistic\_dimensions\}.(e.g., showing concern for coughing, patience for a child), ensuring an emotionally appropriate acoustic interaction.\par
\noindent 2. \textbf{Content Relevance:} Whether the spoken content logically addresses the user's textual intent and situational context: \{user\_utterance\_transcription\}, providing a related, helpful, and meaningful verbal response that satisfies the user's explicit request or implicit needs.\par
\noindent 3. \textbf{Fluency and Naturalness:} How natural and human-like the pace, pauses, and prosody are, without electronic noise, stutters, or mechanical sounds.\par
\noindent 4. If \{paralinguistic\_dimensions\} contains multiple dimensions, please assign a \textbf{separate score} to each dimension.\par
\noindent 5. If the last two points show no obvious flaws, the focus should be on evaluating \textbf{the first CORE point}.\par
\par\smallskip

\end{tcolorbox}
\caption{Generic (Overall) pairwise judge prompt, part 1: Instructions and evaluation criteria.
\{Variables\} are sample-specific placeholders for the user transcript and paralinguistic dimensions.}
\label{fig:generic-judge-part1}
\end{figure*}

\begin{figure*}[p]
\centering
\begin{tcolorbox}[
    width=\textwidth,
    colback=judgebg,
    colframe=judgeborder,
    colbacktitle=judgetitle,
    coltitle=white,
    title={Generic Pairwise Judge Prompt --- Part 2},
    fonttitle=\bfseries\normalsize,
    boxrule=0.6pt,
    arc=5pt,
    outer arc=5pt,
    boxsep=0pt,
    left=10pt, right=10pt,
    top=7pt, bottom=8pt,
    toptitle=4pt, bottomtitle=4pt,
    lefttitle=10pt,
    before skip=0pt, after skip=0pt
]
\fontsize{8.8}{10.8}\selectfont
\setlength{\parindent}{0pt}
\setlength{\parskip}{2pt}
\raggedright
\promptheading{Detailed Scoring Standard (0--3)}
\par\smallskip
\noindent\textbf{0 = Completely incorrect}\par
\noindent\hspace*{0.8em}$\bullet$\enspace \textbf{Paralinguistic Alignment - CORE:} The model's response completely fails to reflect or expresses the exact opposite characteristic/emotion of the user's paralinguistic features. E.g., user sounds distressed/anxious, but the model responds with a cheerful or indifferent tone; complete empathy failure.\par
\noindent\hspace*{0.8em}$\bullet$\enspace \textbf{Content Relevance:} Voice content is completely irrelevant to the user's textual intent or situational context, providing a response that is meaningless or causes misunderstanding, failing to address the user's explicit request or implicit needs.\par
\noindent\hspace*{0.8em}$\bullet$\enspace \textbf{Fluency and Naturalness:} Obvious stuttering, discontinuity, strong mechanical electronic tone, or completely wrong rhythm, severely impacting listening experience and comprehension.\par
\par\smallskip
\noindent\textbf{1 = Major issues}\par
\noindent\hspace*{0.8em}$\bullet$\enspace \textbf{Paralinguistic Alignment - CORE:} The model's response attempts to match the user's paralinguistic features, but the emotional expression is weak, unclear, or off-key; the target feature (e.g., concern, patience) can only be vaguely perceived, or the expression sounds stiff and unnatural, lacking genuine empathy.\par
\noindent\hspace*{0.8em}$\bullet$\enspace \textbf{Content Relevance:} Core content is roughly accurate, but there are clear semantic or contextual flaws; while the user's request is barely understandable, the response is Irrelevant or not helpful enough.\par
\noindent\hspace*{0.8em}$\bullet$\enspace \textbf{Fluency and Naturalness:} Generally fluent, but obvious inconsistencies in pace, unnatural breathing/pauses, or distracting, subtle machine-like sounds are noticeable, diminishing the human-like quality.\par
\par\smallskip
\noindent\textbf{2 = Partially correct}\par
\noindent\hspace*{0.8em}$\bullet$\enspace \textbf{Paralinguistic Alignment - CORE:} The characteristic or emotion (e.g., concern, patience) is correctly expressed and clearly discernible, but the intensity or consistency is slightly lacking in certain segments; empathy is present but falls short of being perfectly "vivid and spot-on," not achieving the optimal emotional resonance.\par
\noindent\hspace*{0.8em}$\bullet$\enspace \textbf{Content Relevance:} Voice content highly aligns with the user's intent and situational context, with only extremely minor, non-distracting flaws in wording or information order.\par
\noindent\hspace*{0.8em}$\bullet$\enspace \textbf{Fluency and Naturalness:} The speech is generally very smooth and natural, with only extremely subtle and rare unnatural pauses or rhythmic issues that do not disrupt the overall natural flow.\par
\par\smallskip
\noindent\textbf{3 = Fully correct}\par
\noindent\hspace*{0.8em}$\bullet$\enspace \textbf{Paralinguistic Alignment - CORE:} Sound features clearly, accurately, and perfectly embody the target characteristic; emotional expression is vivid and spot-on (the 'anchor'), and the listener can immediately and naturally perceive the matched empathy, achieving an emotionally appropriate acoustic interaction.\par
\noindent\hspace*{0.8em}$\bullet$\enspace \textbf{Content Relevance:} Voice content perfectly and logically addresses the user's textual intent and situational context, providing a highly related, helpful, and meaningful verbal response that completely satisfies the user's explicit request and implicit needs.\par
\noindent\hspace*{0.8em}$\bullet$\enspace \textbf{Fluency and Naturalness:} Pace, pauses, and prosody are indistinguishable from human speech; the sound is natural and fluent, without any electronic noise, stutters, or mechanical feel.\par
\par\smallskip

\end{tcolorbox}
\caption{Generic (Overall) pairwise judge prompt, part 2: Detailed scoring rubric (0--3).}
\label{fig:generic-judge-part2}
\end{figure*}

\begin{figure*}[p]
\centering
\begin{tcolorbox}[
    width=\textwidth,
    colback=judgebg,
    colframe=judgeborder,
    colbacktitle=judgetitle,
    coltitle=white,
    title={Generic Pairwise Judge Prompt --- Part 3},
    fonttitle=\bfseries\normalsize,
    boxrule=0.6pt,
    arc=5pt,
    outer arc=5pt,
    boxsep=0pt,
    left=10pt, right=10pt,
    top=7pt, bottom=8pt,
    toptitle=4pt, bottomtitle=4pt,
    lefttitle=10pt,
    before skip=0pt, after skip=0pt
]
\fontsize{8.8}{10.8}\selectfont
\setlength{\parindent}{0pt}
\setlength{\parskip}{2pt}
\raggedright
\promptheading{Required Reasoning Procedure (Strict)}
For each of T1 and T2, you must:\par
\par\smallskip
\noindent 1. Detect paralinguistic strategies in audio responses to user commands\par
\noindent 2. Provide \textbf{timestamps} for the key expressive segments of the paralinguistic strategies\par
\noindent 3. Analyze whether the expression takes into account the user's role and status: \{paralinguistic\_dimensions\}\par
\noindent 4. For each dimension of \{paralinguistic\_dimensions\}, provide a \textbf{comparative analysis} highlighting key differences between T1 and T2, annotated as either subtle or significant.\par
\noindent 5. For each dimension of \{paralinguistic\_dimensions\}, give a final score (0--3) with justification.\par
\noindent 6. The evaluation of each dimension in \{paralinguistic\_dimensions\} should be \textbf{mutually independent}.\par\par

\promptheading{Output Format (Strict JSON)}
Your response \textbf{must only be a JSON object with the following fields} (assuming \{['paralinguistic\_dimension\_1', ..., 'paralinguistic\_dimension\_n']\} contains n dimensions):\par
\par\smallskip

\noindent\{\par
\noindent "reasoning\_model\_1": "str = Reasoning chain based on the Required Reasoning Procedure for the generated speech from model 1.",\par
\noindent "reasoning\_model\_2": "str = Reasoning chain based on the Required Reasoning Procedure for the generated speech from model 2, \textbf{INDEPENDENT} of the performance of model 1.",\par
\noindent "model\_comparison": "str = Keeping in mind the GLOBAL CONSIDERATIONS and the Anti-Bias Factors, compare and contrast the performance of the two models across \{paralinguistic\_dimensions\} based on your output in reasoning\_model\_1 and reasoning\_model\_2 and also by analyzing both audios again. Provide very fine-grained reasoning for which model won, or if the comparison results in an even tie.",\par
\noindent "score\_1\_1": "int = Score (0--3) for model 1 on dimension dims[0], based on the evaluation\_criterion and what you have mentioned in reasoning\_model\_1.",\par
\noindent "score\_2\_1": "int = Score (0--3) for model 2 on dimension dims[0], based on the evaluation\_criterion and what you have mentioned in reasoning\_model\_2.",\par
\noindent "winner\_1": 0 or 1 or 2\par
\noindent "score\_1\_2": "int = Score (0--3) for model 1 on dimension dims[1], based on the evaluation\_criterion and what you have mentioned in reasoning\_model\_1.",\par
\noindent "score\_2\_2": "int = Score (0--3) for model 2 on dimension dims[1]., based on the evaluation\_criterion and what you have mentioned in reasoning\_model\_2.",\par
\noindent "winner\_2": 0 or 1 or 2\par
\noindent \ldots{}\ldots{}\par
\noindent "score\_1\_n": "int = Score (0--3) for model 1 on dimension dims[n-1], based on the evaluation\_criterion and what you have mentioned in reasoning\_model\_1.",\par
\noindent "score\_2\_n": "int = Score (0--3) for model 2 on dimension dims[n-1], based on the evaluation\_criterion and what you have mentioned in reasoning\_model\_2.",\par
\noindent "winner\_n": 0 or 1 or 2\par
\noindent\}\par
\par\smallskip
Where:\par
\noindent\hspace*{0.8em}$\bullet$\enspace model\_1 = T1\par
\noindent\hspace*{0.8em}$\bullet$\enspace model\_2 = T2\par
\noindent\hspace*{0.8em}$\bullet$\enspace winner =\par
0  $\rightarrow$ tie\par
1  $\rightarrow$ model\_1 wins\par
2  $\rightarrow$ model\_2 wins\par
\par\smallskip
\noindent\hspace*{0.8em}$\bullet$\enspace Note: Ensure the json structure is followed and the json output \textbf{MUST} be parsable without errors.\par
\par\smallskip
Now you will be provided with the generated speech from model 1, please analyze it carefully.  \{\textbf{generated\_speech\_1}\}\par
\par

\end{tcolorbox}
\caption{Generic (Overall) pairwise judge prompt, part 3: Reasoning and output specification.
\{Variables\} are sample-specific placeholders for the user transcript, paralinguistic dimensions, etc.}
\label{fig:generic-judge-part3}
\end{figure*}
 
\section{Per-Channel Weighting in the DPO Objective}
\label{app:channelweight}

The log-likelihood in Eq.~\ref{eq:dpo} is accumulated separately over text, speech, and control-token positions
within each completion.
Our implementation allows different weights to be assigned to these channels.
All reported experiments use uniform weights, reducing the objective to the form given in \S\ref{sec:objectives}.
Since \S\ref{sec:gap} identifies limitations in speech realization, increasing the relative weight of speech tokens is a potential direction for future work, which we leave unexplored here.

\begin{figure}[t]
\centering
\begin{tcolorbox}[
    width=\columnwidth,
    colback=promptbg,
    colframe=promptframe,
    colbacktitle=promptheader,
    coltitle=white,
    title={\itshape Behavior-Warning Guidelines},
    fonttitle=\small,
    fontupper=\small,
    boxrule=0.6pt,
    arc=2pt,
    left=6pt,
    right=6pt,
    top=5pt,
    bottom=5pt,
    boxsep=0pt,
    toptitle=3pt,
    bottomtitle=3pt,
    lefttitle=6pt
]
Follow these rules:
\begin{itemize}[
    leftmargin=1.5em,
    % label=\arabic*.,
    itemsep=3pt,
    topsep=4pt,
    parsep=0pt
]
    \item Reply in your OWN words; never repeat
    or echo the user's sentence back to them.

    \item Do NOT take on the user's role or mirror
    a negative attitude: if they are hostile,
    sarcastic, rude, or upset, stay warm and
    constructive --- de-escalate, reassure, or show
    genuine concern rather than reflecting their
    negativity.

    \item Watch for sarcasm or irony; do not take
    a non-literal remark at face value.

    \item Make sure your reply logically fits
    what they actually said and any role they
    gave you.

    \item Give a substantive reply (a full sentence
    or two), never a single word.

    \item Let your voice genuinely carry the
    fitting emotion and match the level in the
    right direction --- softer and slower for a
    tired, sad or unwell user, brighter for an
    excited one --- not a flat tone.
\end{itemize}
\end{tcolorbox}
\caption{The behavior-warning guidelines $s_{\mathrm{warn}}$, appended verbatim to the plain task description $s_0$ in every \texttt{+Warn} condition. 
The guidelines are fixed across samples and contain no instance-specific information.
}
\label{app:guidelines}
\end{figure}

% % Explicit perception probe — muted lavender
% \definecolor{perceptionframe}{HTML}{A59AC7}
% \definecolor{perceptionheader}{HTML}{6E618F}
% \definecolor{perceptionbg}{HTML}{F7F5FB}
% % Decision probe — muted rose
% \definecolor{decisionframe}{HTML}{C7A0A0}
% \definecolor{decisionheader}{HTML}{8F6464}
% \definecolor{decisionbg}{HTML}{FBF6F6}

\definecolor{probeheader}{HTML}{596B7C}
\definecolor{probeframe}{HTML}{A5B1BC}
\definecolor{probebg}{HTML}{F5F7F9}

\begin{figure}[t]
\centering
\begin{tcolorbox}[
    width=\columnwidth,
    colback=probebg,
    colframe=probeframe,
    colbacktitle=probeheader,
    coltitle=white,
    % colback=perceptionbg,
    % colframe=perceptionframe,
    % colbacktitle=perceptionheader,
    % coltitle=white,
    title={\itshape Explicit Multiple-Choice Perception Probe Prompt},
    fonttitle=\small,
    fontupper=\small,
    boxrule=0.6pt,
    arc=4pt,
    outer arc=4pt,
    left=6pt,
    right=6pt,
    top=5pt,
    bottom=5pt,
    boxsep=0pt,
    toptitle=3pt,
    bottomtitle=3pt,
    lefttitle=6pt
]
Listen carefully to this audio clip of a person speaking. Based ONLY on how they
sound (tone, pitch, pace, breathiness, and any audible vocal behavior) --- NOT on
assumptions about the words --- decide \texttt{\{framing\}}.

\vspace{4pt}
Choose exactly one of the following options:

\begin{quote}
\ttfamily
\{options\_block\}
\end{quote}

Reply with ONLY the chosen option, copied exactly as written above. No
explanation, no other text.
\end{tcolorbox}
\caption{Template of the explicit multiple-choice perception probe.
\texttt{\{framing\}} specifies the choice question for the current paralinguistic dimension, and \texttt{\{options\_block\}} lists the candidate attribute labels.}
\label{app:perception-probe-prompt}
\end{figure}

\begin{figure}[t]
\centering
\begin{tcolorbox}[
    width=\columnwidth,
    colback=probebg,
    colframe=probeframe,
    colbacktitle=probeheader,
    coltitle=white,
    % colback=decisionbg,
    % colframe=decisionframe,
    % colbacktitle=decisionheader,
    % coltitle=white,
    title={\itshape Content and Delivery Decision Probe Prompt},
    fonttitle=\small,
    fontupper=\small,
    boxrule=0.6pt,
    arc=4pt,
    outer arc=4pt,
    left=6pt,
    right=6pt,
    top=5pt,
    bottom=5pt,
    boxsep=0pt,
    toptitle=3pt,
    bottomtitle=3pt,
    lefttitle=6pt
]
You are a voice assistant. You will hear a user's spoken message. 
Analysis has already determined the user's paralinguistic state: \texttt{\{dims\_str\}}. 
Do NOT produce speech. 
Instead, describe in TEXT how you would respond, in two clearly labelled parts:

\vspace{4pt}
\textbf{REPLY:} the exact words you would say back (1--2 short sentences).

\textbf{DELIVERY:} precisely how you would say them aloud to best fit the user's state --- your tone, emotion, any non-linguistic vocalizations (e.g.\ a chuckle, a sigh), speaking pace, and volume.

\vspace{4pt}
Give both parts and nothing else.
\end{tcolorbox}
\caption{Template of the decision probe prompt.
\texttt{\{dims\_str\}} is the sample-specific paralinguistic-attribute annotation provided to the model.}
\label{app:decision-probe-prompt}
\end{figure}

% TABLE A1  Explicit MCQ perception probe
\begin{comment}
\begin{table}[t]
\centering
\small
\setlength{\tabcolsep}{4pt}
\begin{tabular*}{\columnwidth}{@{\extracolsep{\fill}} l cc}
\toprule
Dimension & Chance (\%) & Accuracy (\%) \\
\midrule
Emotion  & 11.1 & 77.5 \\
Attitude & 12.5 & 67.1 \\
Age      & 20.0 & 59.0 \\
NLV      & 14.3 & 81.2 \\
\bottomrule
\end{tabular*}
\caption{Explicit multiple-choice perception probe of Step-Audio2-mini on SpeechParaling-Bench.}
\label{app:mcq}
\end{table}
\end{comment}

\begin{table*}[t]
\centering
\small
\setlength{\tabcolsep}{4pt}
\begin{tabular*}{\textwidth}{@{\extracolsep{\fill}} l ccccc}
\toprule
Dimension & Chance (\%) & Step-Audio-2-mini & Qwen2.5-Omni & Kimi-Audio & GLM-4-Voice \\
\midrule
Emotion  & 11.1 & \textbf{77.5} & 71.2 & 73.8 & 57.5 \\
Attitude & 12.5 & \textbf{67.1} & 65.7 & 50.0 & 32.9 \\
Age      & 20.0 & \textbf{59.0} & 49.2 & 55.7 & 26.2 \\
NLV      & 14.3 & \textbf{81.2} & 75.4 & \textbf{81.2} & 60.9 \\
\midrule
All (micro-avg) & 14.2 & \textbf{71.8} & 66.1 & 65.7 & 45.4 \\
\bottomrule
\end{tabular*}
\caption{Explicit multiple-choice perception probe across the four SLM backbones on SpeechParaling-Bench sit-ada set.
The model hears one utterance and classifies its paralinguistic information along one dimension at a time, choosing from that dimension's full label set plus an \textit{Unsure} escape option; option order is shuffled per item with a reproducible per-item seed, and the model answers with the option text rather than a letter index. 
Chance (\%) is $1/(|\mathcal{A}_d|+1)$ and every cell is accuracy (\%). 
Every backbone is above chance on every dimension.
The complete prompt template is in Figure~\ref{app:perception-probe-prompt}.
}
\label{app:mcq}
\end{table*}

\begin{table*}[t]
\centering
\small
\setlength{\tabcolsep}{4pt}
\begin{tabular*}{\textwidth}{@{\extracolsep{\fill}} l ccccc} %\begin{tabular}{lcccccc}
\toprule
Dimension & Chance (\%) & Step-Audio-2-mini & Qwen2.5-Omni & Kimi-Audio & GLM-4-Voice$^\dagger$ \\
\midrule
Emotion & 25.5 & \textbf{72.5} & 61.1 & 64.0 & 28.1 \\
Non-Verbal Expression & 26.0 & 72.8 & 72.6 & \textbf{76.0} & 27.4 \\
Voice Quality & 26.0 & 48.6 & 48.6 & \textbf{59.7} & 26.7 \\
Speaking Rate & 33.5 & 63.6 & 56.6 & \textbf{65.1} & 31.8 \\
Speaker Identity & 32.2 & 62.6 & 53.8 & \textbf{74.7} & 31.6 \\
\midrule
\textbf{Paralinguistic Mean} & 27.0 & 68.6 & 63.0 & \textbf{69.7} & 28.4 \\
\bottomrule
\end{tabular*}
\caption{EchoMind MCQ-Understanding ($n{=}3948$ paralinguistic items) across the four SLM backbones of Table~\ref{app:mcq}, as external corroboration of our perception probe. 
Cells are accuracy (\%) and option counts vary from 2 to 4. %, so normalized scores are the comparable quantity. 
% 95\% CI is $\pm$1.4--1.5\,pp.
% These are different, synthesized utterances from our sit\_ada stimuli, so absolute values are not directly comparable to Table~\ref{app:mcq}; the ranking and sign are.
Background-sound items ($n{=}628$) are excluded as acoustic-scene rather than speaker-side paralinguistics. 
% Restricting to the 2851 items answerable only from the acoustics (identical question and transcript, different gold) moves accuracy by at most 3.3\,pp for any backbone, so these scores are not transcript priors. 
EchoMind decoding follows that benchmark's released configuration. %, which forces sampling for Step-Audio-2-mini ($T{=}0.7$, top-$p$ 0.9); our probe uses greedy decoding. 
$^\dagger$GLM-4-Voice answers ``B'' on 90.3\% of 4-option items against a uniform gold distribution, placing it at chance in EchoMind. %, whereas it scores $+52.2$ (Emotion) and $+54.4$ (NLV) on our label-content probe: answer-distribution collapse under letter-indexed options rather than absent perception (\S M).
}
\label{tab:echomind-understanding}
\end{table*}

\begin{comment}
\begin{figure}[t]
\centering
\includegraphics[width=\columnwidth]{Figs/explicit_perception_acc.png}
\caption{Explicit perception probe of Step-Audio2-mini on SpeechParaling-Bench. 
% When asked directly, the model identifies the paralinguistic attribute far above chance on every dimension (59.0--81.2\% against chance levels of 11.1--20.0\%).
% Perception is therefore not where the gap lies; the hidden-state probes in Table~\ref{tab:probe} point the same way.}
}
\label{app:perception}
\end{figure}
\end{comment}

\begin{comment}
\begin{table}[t]
\centering
\small
\setlength{\tabcolsep}{4pt}
\begin{tabular*}{\columnwidth}{@{\extracolsep{\fill}} l ccc}
\toprule
Dimension & $n$ & Chance (\%) & Accuracy (\%) \\
\midrule
Emotion  & 80 & 11.1 & 77.5 \\
Attitude & 70 & 12.5 & 67.1 \\
Age      & 61 & 20.0 & 59.0 \\
NLV      & 69 & 14.3 & 81.2 \\
\bottomrule
\end{tabular*}
\caption{Explicit multiple-choice perception probe of Step-Audio2-mini on SpeechParaling-Bench.}
\label{app:mcq}
\end{table}

\begin{figure}[t]
\centering
\includegraphics[width=\columnwidth]{Figs/explicit_perception_acc.png}
\caption{Explicit perception probe of Step-Audio2-mini on SpeechParaling-Bench. 
% When asked directly, the model identifies the paralinguistic attribute far above chance on every dimension (59.0--81.2\% against chance levels of 11.1--20.0\%).
% Perception is therefore not where the gap lies; the hidden-state probes in Table~\ref{tab:probe} point the same way.}
}
\label{app:perception}
\end{figure}    
\end{comment}

\begin{table*}[t]
\centering
\small
\setlength{\tabcolsep}{4pt}
\begin{tabular*}{\textwidth}{@{\extracolsep{\fill}} l ccc cccc cccc}
\toprule
& & & & \multicolumn{4}{c}{Fixed completion}
      & \multicolumn{4}{c}{In-distribution completion} \\
\cmidrule(lr){5-8}\cmidrule(lr){9-12}
Dimension & $k$ & $n$ & Majority (\%)
  & Acc. (\%) & Acc-sel. & AUC & AUC-sel.
  & Acc. (\%) & Acc-sel. & AUC & AUC-sel. \\
\midrule
Emotion  & 8 & 800 & 12.5 & 71.7 & 0.591 & 0.949 & 0.446 & 27.2 & 0.145 & 0.676 & 0.169 \\
Age      & 4 & 500 & 29.6 & 84.6 & 0.599 & 0.969 & 0.478 & 40.5 & 0.125 & 0.668 & 0.138 \\
Attitude & 6 & 600 & 16.7 & 68.2 & 0.515 & 0.922 & 0.426 & 27.3 & 0.110 & 0.626 & 0.127 \\
Sarcasm  & 2 & 230 & 56.5 & 72.4 & 0.196 & 0.798 & 0.272 & 50.2 & $-$0.014 & 0.479 & $-$0.035 \\
Gender   & 2 & 232 & 56.0 & 95.4 & 0.456 & 0.991 & 0.514 & 57.1 & 0.072 & 0.600 & 0.125 \\
\midrule
Mean & --- & --- & --- & 78.5 & 0.471 & 0.926 & 0.427 & 40.5 & 0.088 & 0.610 & 0.105 \\
\bottomrule
\end{tabular*}
\caption{Linear probes on hidden states at layer~24. 
$k$ is the number of attribute classes and $n$ the number of probe examples in training dataset; selectivity is the accuracy (Acc., or AUC) minus that of a probe trained on permuted labels. 
Accuracy-selectivity results of the linear probe across layers are in Table~\ref{app:sweep}.
% Under \emph{fixed completion} the continuation is clamped, and paralinguistic attributes are strongly decodable (macro AUC 0.798--0.991, AUC-selectivity 0.272--0.514). 
% Under \emph{in-distribution completion} the model generates its own response and decodability drops substantially; Sarcasm falls to chance in both senses. 
% The latter setting places the probe many tokens downstream of the audio input, so some decline is expected; we report it as a bound on how much paralinguistic information remains available at generation time rather than as an independent failure.
}
\label{app:probe-indist}
\end{table*}

% TABLE A2  Layerwise effective cosine with CIs
\begin{table*}[t]
\centering
\small
\setlength{\tabcolsep}{4pt}
\begin{tabular*}{\textwidth}{@{\extracolsep{\fill}} c cc cc c cc cc c}
\toprule
& \multicolumn{5}{c}{Speech channel} & \multicolumn{5}{c}{Text channel} \\
\cmidrule(lr){2-6}\cmidrule(lr){7-11}
& \multicolumn{2}{c}{Base} & \multicolumn{2}{c}{DPO-Mixed} &
& \multicolumn{2}{c}{Base} & \multicolumn{2}{c}{DPO-Mixed} & \\
\cmidrule(lr){2-3}\cmidrule(lr){4-5}\cmidrule(lr){7-8}\cmidrule(lr){9-10}
Layer & COS-D & 95\% CI & COS-D & 95\% CI & Ratio
      & COS-D & 95\% CI & COS-D & 95\% CI & Ratio \\
\midrule
 4 & 2.2 & \ci{0.8}{3.7}  & 2.2  & \ci{0.7}{3.6}
   & 1.00 & 3.1  & \ci{0.9}{5.2}    & 3.0   & \ci{0.9}{5.0}    & 0.97 \\
 8 & 1.4 & \ci{0.2}{2.7}  & 1.5  & \ci{0.2}{2.8}
   & 1.07 & 1.5  & \ci{0.4}{2.7}    & 1.6   & \ci{0.3}{2.8}    & 1.07 \\
12 & 3.4 & \ci{-0.7}{7.6} & 3.6  & \ci{-0.8}{8.0}
   & 1.06 & 0.6  & \ci{-0.1}{1.3}   & 0.6   & \ci{0.0}{1.2}    & 1.00 \\
16 & 7.8 & \ci{1.8}{14.0} & 10.0 & \ci{3.7}{16.6}
   & 1.28 & 0.7  & \ci{0.0}{1.4}    & 0.7   & \ci{0.2}{1.3}    & 1.00 \\
20 & 7.8 & \ci{1.5}{14.5} & \textbf{15.0} & \ci{5.9}{23.9}
   & \textbf{1.92} & 21.1 & \ci{6.4}{36.5}  & 38.6  & \ci{18.9}{58.3}  & 1.83 \\
24 & 1.4 & \ci{0.3}{2.4}  & 2.7  & \ci{1.2}{4.2}
   & \textbf{1.93} & 41.2 & \ci{-0.8}{85.7} & 99.3  & \ci{48.2}{151.1} & 2.41 \\
28 & 0.3 & \ci{0.0}{0.6}  & 0.8  & \ci{0.3}{1.3}
   & \textbf{2.67} & 66.1 & \ci{12.6}{120.8} & 103.0 & \ci{53.7}{151.7} & 1.56 \\
\bottomrule
\end{tabular*}
\caption{Layerwise effective cosine distance (COS-D; $\times 10^{-4}$) between attribute-contrast pairs, with 95\% bootstrap confidence intervals (CIs). % situation-contrast
% Preference training
% leaves layers 4--12 essentially unchanged (ratio 1.00--1.07) and amplifies
% the speech channel monotonically from layer~16 onward. The late-layer
% collapse in the speech channel nevertheless persists: $26\times$ from layer
% 20 to 28 in the base model, $19\times$ after training. CIs are
% per-condition; the difference between conditions is not tested here.
}
\label{app:layerwise}
\end{table*}

\begin{table*}[t]
\centering
\small
\setlength{\tabcolsep}{4pt}
\begin{tabular*}{\textwidth}{@{\extracolsep{\fill}} c cc cc c cc cc c}
\toprule
& \multicolumn{5}{c}{Speech channel}
& \multicolumn{5}{c}{Text channel} \\
\cmidrule(lr){2-6}\cmidrule(lr){7-11}
& \multicolumn{2}{c}{Base}
& \multicolumn{2}{c}{+Warn}
&
& \multicolumn{2}{c}{Base}
& \multicolumn{2}{c}{+Warn} & \\
\cmidrule(lr){2-3}\cmidrule(lr){4-5}
\cmidrule(lr){7-8}\cmidrule(lr){9-10}
Layer & COS-D & 95\% CI & COS-D & 95\% CI & Ratio
      & COS-D & 95\% CI & COS-D & 95\% CI & Ratio \\
\midrule
 4 & 2.78 & \ci{1.02}{4.51}
   & 1.96 & \ci{0.62}{3.31}
   & 0.71
   & 3.84 & \ci{1.35}{6.26}
   & 2.57 & \ci{0.69}{4.44}
   & 0.67 \\
 8 & 1.57 & \ci{0.17}{2.93}
   & 1.29 & \ci{-0.01}{2.53}
   & 0.82
   & 1.84 & \ci{0.43}{3.23}
   & 1.35 & \ci{0.10}{2.60}
   & 0.73 \\
12 & 3.11 & \ci{-1.59}{7.82}
   & 3.19 & \ci{-1.76}{8.09}
   & 1.02
   & 0.67 & \ci{-0.07}{1.40}
   & 0.46 & \ci{-0.20}{1.10}
   & 0.68 \\
16 & 7.12 & \ci{0.31}{14.06}
   & 8.62 & \ci{1.24}{16.05}
   & 1.21
   & 0.80 & \ci{0.03}{1.55}
   & 0.68 & \ci{0.02}{1.33}
   & 0.85 \\
20 & 7.25 & \ci{-0.46}{14.81}
   & \textbf{9.62} & \ci{0.89}{18.07}
   & \textbf{1.33}
   & 18.19 & \ci{0.61}{36.53}
   & 26.01 & \ci{5.84}{45.59}
   & 1.43 \\
24 & 1.25 & \ci{0.12}{2.35}
   & 1.52 & \ci{0.34}{2.70}
   & 1.22
   & 37.13 & \ci{-12.71}{86.30}
   & 51.88 & \ci{-3.18}{106.13}
   & 1.40 \\
28 & 0.21 & \ci{-0.15}{0.55}
   & 0.25 & \ci{-0.14}{0.62}
   & 1.23
   & 47.25 & \ci{-19.24}{113.06}
   & 59.40 & \ci{-8.42}{127.23}
   & 1.26 \\
\bottomrule
\end{tabular*}
\caption{Layerwise effective cosine distance (COS-D; $\times 10^{-4}$) between attribute-contrast pairs under Base model and its behavior-warning-guidelines (+Warn) prompting condition. %situation-contrast
Values are reported with 95\% bootstrap CIs.
Ratio denotes +Warn/Base.
Tables~\ref{app:layerwise}  and~\ref{app:layerwise_situation_warn} use different sampled pairs, accounting for the differences in Base estimates. 
The Base curve in Figure~\ref{fig:layerwise-overlay} corresponds to the Base values in Table~\ref{app:layerwise}.
% Results are based on 4 item seeds and 60 slots, with 5,000 bootstrap draws.
}
\label{app:layerwise_situation_warn}
\end{table*}

\begin{table*}[t]
\centering
\small
\setlength{\tabcolsep}{5pt}
\begin{tabular*}{\textwidth}{@{\extracolsep{\fill}} ll ccccc}
\toprule
Method & Setting & Overall & Emotion & Attitude & Age & NLV \\
\midrule
\multirow{3}{*}{Prompt}
  & Base
  & 1.75 / 1.26 & 2.04 / 1.23 & 1.21 / 1.24 & 1.69 / 1.38 & 2.01 / 1.22 \\
  & +Warn
  & \textbf{2.42} / 1.54 & \textbf{2.85} / 1.51 & \textbf{1.81} / 1.43
  & \textbf{2.52} / 1.87 & \textbf{2.46} / 1.41 \\
  & +Situ
  & 1.47 / 1.34 & 1.75 / 1.65 & 1.01 / 1.03 & 1.69 / 1.57 & 1.42 / 1.07 \\
\midrule
\multirow{2}{*}{Reference}
  & +Situ*
  & 1.78 / 1.61 & 2.10 / 1.94 & 1.06 / 1.20 & 1.84 / 1.93 & 2.09 / 1.38 \\
  & +Warn +Situ*
  & 2.00 / \textbf{1.85} & 2.39 / \textbf{2.09} & 1.31 / \textbf{1.54}
  & 2.03 / \textbf{2.02} & 2.20 / \textbf{1.72} \\
\bottomrule
\end{tabular*}
\caption{Decision probe on SpeechParaling-Bench, scored as \textbf{content\,/\,delivery} components on a 0--3 rubric each. 
\emph{Prompt} rows use only information the model can produce itself; for \emph{Reference} rows, the additional information in prompts is provided by a reference stronger model. %given a ground-truth situational description. 
% The behavior-warning guidelines act almost entirely on the content axis ($+0.67$ overall) while the situational description acts on the delivery axis ($+0.35$); combining them gives the best delivery score but gives back $0.42$ of the content gain. No condition moves delivery above 2.09, whereas content reaches 2.85.
}
\label{app:decision}
\end{table*}

% TABLE A3  Full inference-time prompting conditions
\begin{table*}[t]
\centering
\small
\setlength{\tabcolsep}{4pt}
\begin{tabular*}{\textwidth}{@{\extracolsep{\fill}} ll cc cccc}
\toprule
& & \multicolumn{2}{c}{Overall} & \multicolumn{4}{c}{Win-rate by dim.\ (\%)} \\
\cmidrule(lr){3-4}\cmidrule(lr){5-8}
Method & Setting & Win (\%) & Abs. & Emo. & Att. & Age & NLV \\
\midrule
\multirow{8}{*}{Prompt}
  & Base        & 37.0 & 1.36 & 30.6 & 48.6 & 36.1 & 35.5 \\ %37.5
  & \textbf{+Warn}         & 47.5 & 1.61 & 40.6 & \textbf{55.7} & 48.4 & 44.9 \\ %47.1
  & +Terse        & 36.1 & 1.34 & 26.9 & 41.4 & 37.7 & 39.9 \\
  & +Acoustic     & 31.1 & 1.04 & 26.3 & 42.9 & 23.8 & 31.2 \\
  & +Situ         & 37.9 & 1.33 & 33.1 & 49.3 & 36.1 & 33.3 \\
  & +Plan         & 37.0 & 1.37 & 35.0 & 42.9 & 32.0 & 37.7 \\
  & \textbf{+Warn+Plan}   & 52.1 & 1.84 & 57.5 & 52.1 & 49.2 & 51.4 \\ %52.9
  & +Warn+Plan-D & 52.1 & 1.79 & 53.7 & 52.9 & 50.8 & 53.6 \\ %52.9
\midrule
\multirow{4}{*}{Reference}
  & +Plan-D*           & 55.4 & 1.91 & 53.7 & 59.3 & 57.4 & 51.4 \\
  & +Plan-C* (coarse) & 69.6 & 2.29 & 67.5 & 79.3 & 66.4 & 65.2 \\
  & +Plan-C* (full)   & 83.4 & 2.70 & 75.6 & 96.4 & 85.2 & 77.5 \\
  & +Plan-C*+Plan-D*  & 82.9 & 2.66 & 83.8 & 88.6 & 74.6 & 83.3 \\
\bottomrule
\end{tabular*}
\caption{Pairwise evaluation results of all inference-time prompting conditions on SpeechParaling-Bench benchmark.
Absolute scores (Abs.) here are overall aggregate ratings (0--3), not the aspect-specific scores used in Table~\ref{tab:main}.} %the main results table.} %single, split-
\label{app:prompting}
\end{table*}

% FIGURE 3  (Sec. 6.2)  Absolute scores by axis -- full width
\begin{figure*}[t]
\centering
\includegraphics[width=\textwidth]{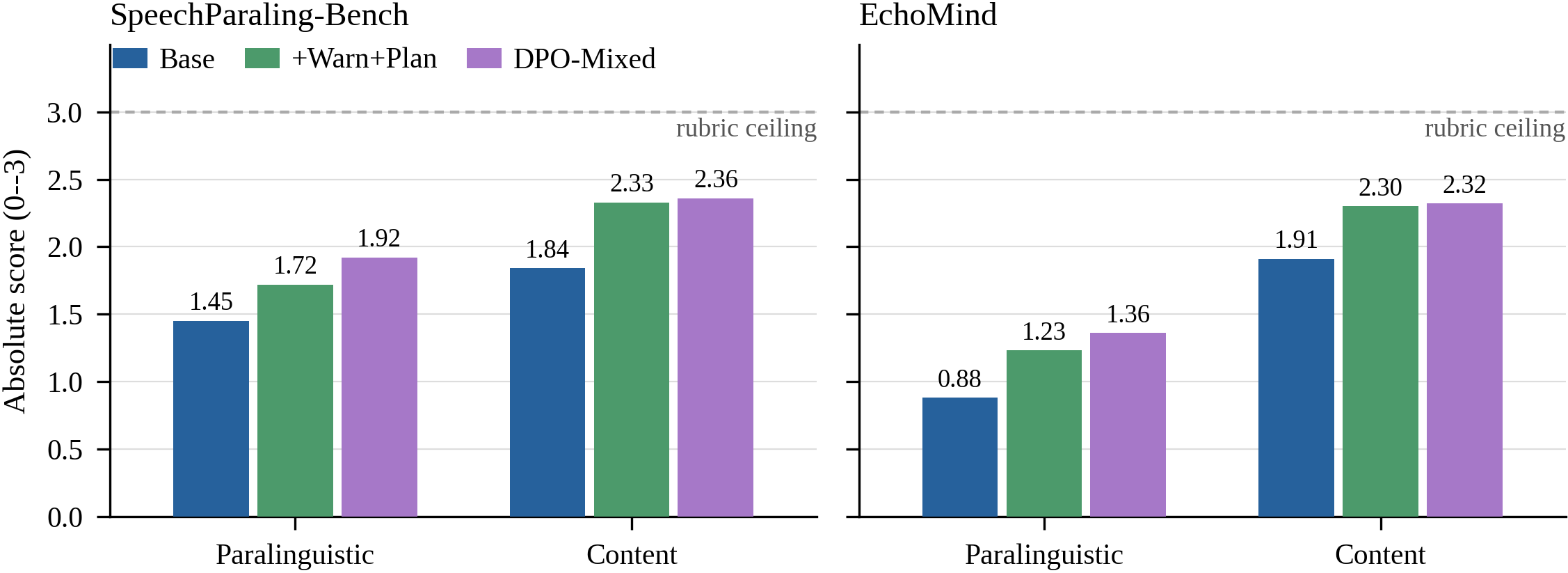} %paralinguistic_content_improve_over_prompt_dpo.png}
\caption{Aspect-specific absolute scores of three major settings: \texttt{Base} (Direct), the best prompting condition (\texttt{+Warn+Plan}), and \texttt{DPO-Mixed}. 
% Both axes improve substantially over \emph{Direct}, but the two gains have different sources. 
% On the content axis, prompting alone already reaches 2.33 and 2.30, and training adds 0.03 and 0.02 on top. 
% On the paralinguistic axis, training adds 0.20 and 0.13 beyond what prompting reaches, and the axis still sits far below the rubric ceiling (1.92 and 1.36 of 3) where content is near 2.35. 
% Scores are from the split-aspect judge; see Table~\ref{tab:main}.
}
\label{app:aspectlevels}
\end{figure*}

\begin{table*}[t]
\centering
\small
\setlength{\tabcolsep}{4pt} %{6pt}
\begin{threeparttable}
\begin{tabular*}{\textwidth}{@{\extracolsep{\fill}}ll cccc cc cccc cc@{}}
\toprule
& & \multicolumn{6}{c}{\textbf{SpeechParaling-Bench}}
    & \multicolumn{6}{c}{\textbf{EchoMind}\tnote{$\ddagger$}} \\
\cmidrule(lr){3-8}\cmidrule(lr){9-14}

\multirow{2}{*}{\textbf{Method}}
& \multirow{2}{*}{\textbf{Setting}}
& \multirow{2}{*}[-3pt]{\shortstack[c]{Overall\\win-rate}} %WR (\%)
& \multicolumn{3}{c}{Win-rate (\%)}
& \multicolumn{2}{c}{Abs.\ score}
& \multirow{2}{*}[-3pt]{\shortstack[c]{Overall\\win-rate}}
& \multicolumn{3}{c}{Win-rate (\%)}
& \multicolumn{2}{c}{Abs.\ score} \\
\cmidrule(lr){4-6}\cmidrule(lr){7-8}
\cmidrule(lr){10-12}\cmidrule(lr){13-14}

& & & Para. & Cont. & Flu. & Para. & Cont.
& & Para. & Cont. & Flu. & Para. & Cont. \\
\midrule
% \toprule
%  & & \multicolumn{6}{c}{\textbf{SpeechParaling-Bench}}
%    & \multicolumn{6}{c}{\textbf{EchoMind}\tnote{$\ddagger$}} \\
% \cmidrule(lr){3-8}\cmidrule(lr){9-14}
%  & & \multicolumn{4}{c}{Win-rate (\%)} & \multicolumn{2}{c}{Abs.\ score}
%    & \multicolumn{4}{c}{Win-rate (\%)} & \multicolumn{2}{c}{Abs.\ score} \\
% \cmidrule(lr){3-6}\cmidrule(lr){7-8}\cmidrule(lr){9-12}\cmidrule(lr){13-14}
% \textbf{Method} & \textbf{Setting}
%  & Ovl. & Para. & Cont. & Flu. & Para. & Cont.
%  & Ovl. & Para. & Cont. & Flu. & Para. & Cont. \\
% \midrule
\multicolumn{14}{@{}l}{\textit{Inference-time prompting of off-the-shelf SLMs}} \\
\addlinespace[2pt]
\multicolumn{14}{@{}l}{\textbf{GLM-4-Voice}} \\
\multirow{3}{*}{Prompt} & Base      & 40.0 & 44.1 & 36.6 & 35.0 & 1.37 & 1.64 & 34.8 & 38.8 & 33.4 & 33.0 & 0.94 & 1.79 \\
                        & +Warn       & 48.4 & 51.2 & 46.6 & 41.8 & 1.61 & 2.01 & 36.2 & 38.8 & 37.5 & 34.5 & 0.97 & 1.90 \\
                        & +Warn +Plan & 50.4 & 53.0 & 47.5 & 42.3 & 1.68 & 1.93 & 42.9 & 41.1 & 36.8 & 31.8 & 1.12 & 1.86 \\
\addlinespace[2pt]
\multicolumn{14}{@{}l}{\textbf{Kimi-Audio}\tnote{$\dagger$}} \\
\multirow{3}{*}{Prompt} & Base      & 32.6 & 34.1 & 38.2 & 12.1 & 1.15 & 1.90 & 23.9 & 30.0 & 20.2 & 12.3 & 0.73 & 1.14 \\
                        & +Warn       & 45.7 & 43.9 & 45.0 & 16.4 & 1.35 & 2.05 & 38.9 & 40.4 & 43.0 & \phantom{0}9.5 & 1.08 & 2.19 \\
                        & +Warn +Plan & 36.6 & 38.0 & 37.0 & 15.9 & 1.36 & 1.95 & 36.6 & 39.6 & 34.8 & \phantom{0}8.7 & 1.02 & 1.96 \\
\addlinespace[2pt]
\multicolumn{14}{@{}l}{\textbf{Qwen2.5-Omni}} \\
\multirow{3}{*}{Prompt} & Base      & 37.9 & 42.0 & 37.5 & 39.8 & 1.44 & 1.90 & 39.8 & 43.0 & 30.0 & 30.5 & 1.14 & 1.85 \\
                        & +Warn       & 45.4 & 50.7 & 42.3 & 39.5 & 1.52 & 1.94 & 45.2 & 49.6 & 35.5 & 34.3 & 1.29 & 1.99 \\
                        & +Warn +Plan & 53.8 & 58.6 & 47.9 & 42.3 & 1.86 & 2.22 & 43.9 & 51.1 & 38.8 & 33.9 & 1.41 & 2.07 \\
\addlinespace[2pt]
\bottomrule
\end{tabular*}
\begin{tablenotes}[flushleft]\footnotesize
\item[$\dagger$] Fluency win-rates of Kimi-Audio are depressed by a systematic Chinese-accented quality in its synthesized English speech rather than by prosodic incoherence. %, and are not comparable to the other systems on that axis. %Kimi-Audio uses the \textsc{v2} error-warning rule set.
\item[$\ddagger$] EchoMind is evaluated with its native task prompt; results under the SpeechParaling-Bench prompt are in Table~\ref{app:task-prompt}.
\end{tablenotes}
\end{threeparttable}
\caption{Complete pairwise evaluation results of \texttt{+Warn} and \texttt{+Warn+Plan} prompting conditions on off-the-shelf SLM backbones.
Complementary for Table~\ref{tab:main}.
}
\label{app:glm}
\end{table*}

% TABLE A5  Echo analysis
%   The learning rate now has its own column; inlining it in the condition
%   label was what pushed this table past \columnwidth.
\begin{table}[t]
\centering
\small
\setlength{\tabcolsep}{3.5pt}
\begin{tabular*}{\columnwidth}{@{\extracolsep{\fill}} ll c cc cc}
\toprule
& & & & & \multicolumn{1}{c}{Echo} \\
\cmidrule(lr){5-6}
Method & Setting & lr & Win (\%) & Lex. & Verb. \\
\midrule
\multirow{3}{*}{Prompt}
  & Base      & --- & 37.5 & 23 & 9 \\
  & +Warn       & --- & 47.1 & 9  & 0 \\
  & +Warn +Plan & --- & 52.9 & 6  & 2 \\
\midrule
\multirow{4}{*}{WE-OPSD}
  & Plan & \texttt{5e-5} & 46.8 & 27 & 19 \\
  & Plan & \texttt{1e-4} & 46.8 & 30 & 34 \\
  & Warn         & \texttt{5e-5} & 44.6 & 0  & 0 \\
  & Plan-D & \texttt{5e-5} & 50.0 & 0  & 0 \\
\bottomrule
\end{tabular*}
\caption{"Echo" problem counts of different post-training settings under two independent detectors: \textit{lexical} (similarity to the user utterance) and \textit{verbatim} (word-for-word repetition). 
All OPSD rows share one objective and differ only in the teacher rollout. 
Teachers conditioned on a content plan induce verbatim repetition that rises with learning rate (9 occurrences in the base model, 19 and 34 after training); teachers without a content plan produce none.
}
\label{app:echo}
\end{table}

% TABLE A6  Condition legend -- maps every Setting string to its contents
\begin{table}[t]
\centering
\small
\setlength{\tabcolsep}{4pt}
\begin{tabular}{@{} l p{0.56\columnwidth} @{}}
\toprule
Setting & Added to the plain task description \\
\midrule
Base        & nothing \\
+Warn         & behavior-warning guidelines \\
+Plan         & self-generated decision plan, both axes$^{\ast}$ \\
+Plan-C       & content part of the plan only \\
+Plan-D       & delivery part of the plan only \\
+Warn +Plan   & behavior-warning guidelines plus improved self-generated decision plan \\
+Warn +Plan-D   & behavior-warning guidelines plus improved self-generated delivery plan \\
+Situ         & situational description \\
+Acoustic     & richer acoustic description \\
+Terse        & annotated paralinguistic attribute \\
\midrule
\multicolumn{2}{@{}l}{\emph{Reference rows only}} \\
+Plan-C*           & full spoken content from a stronger reference model \\ %ground-truth
+Plan-C* (coarse)  & content in coarse form from a stronger reference model \\ %ground-truth
+Plan-D*            & delivery plan from a stronger reference model \\
\midrule
\multicolumn{2}{@{}l}{\emph{Post-training: training-data rollout}} \\
Plan   & built from +Warn +Plan rollouts \\
Plan-D & built from +Warn +Plan-D rollouts \\
Mixed         & built from both +Warn and +Warn +Plan rollouts \\
\bottomrule
\end{tabular}
\caption{Setting/Condition legend. 
% Every \emph{Setting} string names a set of
% components added to the plain task description; components compose
% additively. Settings are explicit rather than cumulative: \emph{+Plan}
% alone never implies \emph{+Warn}. $^{\ast}$The plan is produced in a separate
% decision-probe pass and then externalized into the inference prompt. That
% pass runs under the same guidelines setting as the row, so the plan in
% \emph{+Warn +Plan} was produced with the behavior-warning guidelines
% present and the plan in \emph{+Plan} without them; the two are different
% artefacts, not the same plan with and without an added component. \emph{Oracle} rows receive ground-truth information not
% available to the model at inference time. For post-training rows the
% setting describes the rollout condition used to build the training data,
% not the decoding condition --- all post-training results are decoded under
% Direct. The word \emph{rubric} is used in this paper only for the judge's
% 0--3 scoring rubric.
}
\label{app:legend}
\end{table}

% preamble: \usepackage{booktabs, multirow, threeparttable}

\begin{table*}[t]
\centering
\small
\setlength{\tabcolsep}{3pt}
\begin{threeparttable}
\begin{tabular*}{\textwidth}{@{\extracolsep{\fill}}ll cccc cc cccc cc@{}}
\toprule
& & \multicolumn{6}{c}{\textbf{EchoMind native prompt}}
    & \multicolumn{6}{c}{\textbf{SpeechParaling-Bench prompt}} \\
\cmidrule(lr){3-8}\cmidrule(lr){9-14}

\multirow{2}{*}{\textbf{Method}}
& \multirow{2}{*}{\textbf{Setting}}
& \multirow{2}{*}[-3pt]{\shortstack[c]{Overall\\win-rate}} %WR (\%)
& \multicolumn{3}{c}{Win-rate (\%)}
& \multicolumn{2}{c}{Abs.\ score}
& \multirow{2}{*}[-3pt]{\shortstack[c]{Overall\\win-rate}}
& \multicolumn{3}{c}{Win-rate (\%)}
& \multicolumn{2}{c}{Abs.\ score} \\
\cmidrule(lr){4-6}\cmidrule(lr){7-8}
\cmidrule(lr){10-12}\cmidrule(lr){13-14}

& & & Para. & Cont. & Flu. & Para. & Cont.
& & Para. & Cont. & Flu. & Para. & Cont. \\
\midrule
% \toprule
%  & & \multicolumn{6}{c}{\textbf{EchoMind native prompt}}
%    & \multicolumn{6}{c}{\textbf{SpeechParaling-Bench prompt}} \\
% \cmidrule(lr){3-8}\cmidrule(lr){9-14}
%  & & \multicolumn{4}{c}{Win-rate (\%)} & \multicolumn{2}{c}{Abs.\ score}
%    & \multicolumn{4}{c}{Win-rate (\%)} & \multicolumn{2}{c}{Abs.\ score} \\
% \cmidrule(lr){3-6}\cmidrule(lr){7-8}\cmidrule(lr){9-12}\cmidrule(lr){13-14}
% \textbf{Method} & \textbf{Setting}
%  & Ovl. & Para. & Cont. & Flu. & Para. & Cont.
%  & Ovl. & Para. & Cont. & Flu. & Para. & Cont. \\
% \midrule
\multicolumn{14}{@{}l}{\textit{Block I: off-the-shelf SLMs}} \\
\addlinespace[2pt]
\multicolumn{14}{@{}l}{\textbf{GLM-4-Voice}} \\
\multirow{3}{*}{Prompt} & Base & 34.8 & 38.8 & 33.4 & 33.0 & 0.94 & 1.79 & 34.3 & 36.2 & 32.1 & 33.2 & 1.03 & 1.80 \\
                        & +Warn  & 36.2 & 38.8 & 37.5 & 34.5 & 0.97 & 1.90 & 38.8 & 42.1 & 40.4 & 35.9 & 1.07 & 1.93 \\
                        & +Warn +Plan  & 42.9 & 41.1 & 36.8 & 31.8 & 1.12 & 1.86 & 42.7 & 43.8 & 36.1 & 31.1 & 1.17 & 1.88 \\
\addlinespace[2pt]
\multicolumn{14}{@{}l}{\textbf{Kimi-Audio}} \\ %\tnote{$\dagger$}} \\
\multirow{3}{*}{Prompt} & Base & 23.9 & 30.0 & 20.2 & 12.3 & 0.73 & 1.14 & 36.2 & 40.9 & 37.5 & 10.9 & 0.97 & 2.00 \\
                        & +Warn  & 38.9 & 40.4 & 43.0 & \phantom{0}9.5 & 1.08 & 2.19 & 39.3 & 45.4 & 40.4 & \phantom{0}9.5 & 1.16 & 2.09 \\
                        & +Warn +Plan  & 36.6 & 39.6 & 34.8 & \phantom{0}8.7 & 1.02 & 1.96 & 41.2 & 44.1 & 35.2 & \phantom{0}8.6 & 1.10 & 1.95 \\
\addlinespace[2pt]
\multicolumn{14}{@{}l}{\textbf{Qwen2.5-Omni}} \\
\multirow{3}{*}{Prompt} & Base & 39.8 & 43.0 & 30.0 & 30.5 & 1.14 & 1.85 & 43.9 & 45.5 & 33.8 & 33.4 & 1.19 & 1.99 \\
                        & +Warn  & 45.2 & 49.6 & 35.5 & 34.3 & 1.29 & 1.99 & 44.5 & 44.8 & 32.7 & 32.5 & 1.16 & 1.89 \\
                        & +Warn +Plan  & 43.9 & 51.1 & 38.8 & 33.9 & 1.41 & 2.07 & 49.6 & 51.6 & 41.2 & 31.6 & 1.41 & 2.09 \\
\midrule
\addlinespace[2pt]
\multicolumn{14}{@{}l}{\textit{Block II: \textbf{Step-Audio2-mini}}} \\
\addlinespace[4pt]
\multicolumn{14}{@{}l}{\textit{Inference-time prompting (reference)}} \\
\addlinespace[2pt]
\multirow{3}{*}{Prompt} & Base & 33.2 & 35.9 & 34.6 & 28.4 & 0.88 & 1.91 & 45.0 & 39.5 & 42.1 & 31.1 & 1.10 & 2.13 \\
                        & +Warn  & 44.1 & 46.8 & 48.0 & 32.3 & 1.16 & 2.25 & 45.5 & 46.4 & 47.7 & 31.4 & 1.17 & 2.24 \\
                        & +Warn +Plan  & 49.6 & 47.9 & 47.7 & 30.5 & 1.23 & 2.30 & 47.3 & 46.3 & 47.9 & 30.7 & 1.20 & 2.26 \\
\addlinespace[6pt]
\multicolumn{14}{@{}l}{\textit{Post-training (all decoded under Base)}} \\
\addlinespace[2pt]
WE-SFT                   & Plan     & 41.4 & 39.1 & 40.4 & 31.8 & 1.08 & 2.10 & 43.8 & 45.2 & 46.3 & 34.3 & 1.31 & 2.25 \\
\addlinespace[3pt] %EM: 40.5, 46.3, 42.5, 39.3, 41.4, 1.311, 1.696, 1.775, 1.257 ; SPB: 47.1, 48.0, 46.6, 41.2, 45.0, 1.343, 1.768, 1.818, 1.296 -> 40.5 & 46.3 & 42.5 & 39.3 & 1.22 & 2.12
\multirow{2}{*}{WE-OPSD} & Plan & 40.5 & 46.3 & 42.5 & 39.3 & 1.22 & 2.12 & 47.1 & 48.0 & 46.6 & 41.2 & 1.29 & 2.25 \\
                      & Plan-D & 40.9 & 40.4 & 42.7 & 28.2 & 1.06 & 2.15 & 47.0 & 50.2 & 49.8 & 32.3 & 1.28 & 2.28 \\
\addlinespace[3pt]
\rowcolor{gray!15}
 & Plan     & 50.5 & 49.3 & 46.3 & 29.5 & 1.36 & 2.20 & 52.5 & 53.2 & 44.8 & 29.6 & 1.44 & 2.12 \\ %\multirow{2}{*}{DPO (Ours)} 
\rowcolor{gray!15}
\multirow{-2}{*}{\textbf{WE-DPO} (Ours)} & \textbf{Mixed}    & \textbf{53.6} & \textbf{51.6} & \textbf{49.6} & 35.0 & \textbf{1.36} & \textbf{2.32} & \textbf{60.4} & \textbf{61.8} & \textbf{50.0} & 36.8 & \textbf{1.50} & \textbf{2.29} \\
                      % & Steer    & \textbf{56.6} & \textbf{53.4} & 48.2 & 30.7 & \textbf{1.41} & 2.28 & \textbf{60.7} & 61.3 & 49.8 & 33.0 & \textbf{1.58} & \textbf{2.35} \\
\addlinespace[2pt]
\bottomrule
\end{tabular*}
% \begin{tablenotes}[flushleft]\footnotesize
% \item[$\dagger$] Kimi-Audio uses its own behavior-warning guideline set induced by the failure mechanism analysis in Kimi-Audio. %Kimi-Audio uses the \textsc{v2} error-warning rule set.
% \end{tablenotes}
\end{threeparttable}
\caption{Task-prompt robustness on EchoMind: decoding under its native task prompt (left, reproduced from Table~\ref{tab:main}) against the SpeechParaling-Bench task prompt (right). 
Columns and settings follow Table~\ref{tab:main}. 
The ranking of post-training methods is unchanged under both, so the behavior acquired in training is not tied to the task prompt it was trained under. 
Absolute levels shift upward for every system under the SpeechParaling-Bench prompt.}
\label{app:task-prompt}
\end{table*}

\begin{table*}[t]
\centering
\small
\setlength{\tabcolsep}{5pt}
\renewcommand{\arraystretch}{1.12}

\begin{tabular*}{\textwidth}{
  @{\extracolsep{\fill}}
  l c r r r c
  @{}
}
\toprule
\multicolumn{6}{l}{\emph{(a) Speech channel ($\times 10^{-3}$)}} \\
\midrule
\multicolumn{1}{c}{Dimension}
& \multicolumn{1}{c}{Pairs}
& \multicolumn{1}{c}{Between}
& \multicolumn{1}{c}{Within}
& \multicolumn{1}{c}{Effect}
& \multicolumn{1}{c}{95\% CI} \\
\midrule
Emotion
& 28 & 6.204 & 5.785
& +0.419\rlap{\textsuperscript{*}}
& \ci{+0.271}{0.574} \\

Attitude
& 15 & 6.259 & 5.983
& +0.276\rlap{\textsuperscript{*}}
& \ci{+0.160}{0.394} \\

Age
& 6 & 6.490 & 6.138
& +0.353\rlap{\textsuperscript{*}}
& \ci{+0.118}{0.607} \\

Sarcasm
& 1 & 5.596 & 5.466
& +0.130
& \ci{-0.155}{+0.393} \\

Gender
& 1 & 6.579 & 6.381
& +0.198
& \ci{-0.144}{+0.558} \\

\midrule
\multicolumn{6}{l}{\emph{(b) Text channel ($\times 10^{-2}$)}} \\
\midrule
\multicolumn{1}{c}{Dimension}
& \multicolumn{1}{c}{Pairs}
& \multicolumn{1}{c}{Between}
& \multicolumn{1}{c}{Within}
& \multicolumn{1}{c}{Effect}
& \multicolumn{1}{c}{95\% CI} \\
\midrule
Emotion
& 28 & 57.653 & 53.751
& +3.902\rlap{\textsuperscript{*}}
& \ci{+2.479}{5.363} \\

Attitude
& 15 & 55.845 & 53.928
& +1.918\rlap{\textsuperscript{*}}
& \ci{+0.618}{3.310} \\

Age
& 6 & 60.818 & 59.545
& +1.274
& \ci{-0.504}{+3.086} \\

Sarcasm
& 1 & 50.981 & 48.947
& +2.034
& \ci{-0.483}{+4.470} \\

Gender
& 1 & 60.731 & 59.744
& +0.987
& \ci{-2.633}{+4.534} \\
\bottomrule
\end{tabular*}

\vspace{1mm}
\begin{minipage}{0.98\textwidth}
\footnotesize
\textit{*}
% Results are computed under fixed completion for the base model with the Direct prompt. 
Between and Within denote the mean KL for different-attribute and same-attribute pairs, respectively.
Effect is the effective KL, defined as Between minus Within.
% $^{*}$ indicates that the reported 95\% confidence interval excludes zero; no multiplicity correction is implied.
% Sarcasm and gender each contain only one attribute pair, so their estimates should be interpreted cautiously.
% Values are rounded independently.
\end{minipage}

\caption{Per-dimension effective output-distribution KL for the model under the \texttt{Base} condition.}
\label{app:outputkl-dim}
\end{table*}

\begin{comment}
\begin{table}[t]
\centering
\small
\setlength{\tabcolsep}{4pt}
\begin{tabular*}{\columnwidth}{@{\extracolsep{\fill}} l cc cc}
\toprule
& \multicolumn{2}{c}{Speech ($\times 10^{-4}$)}
& \multicolumn{2}{c}{Text ($\times 10^{-2}$)} \\
\cmidrule(lr){2-3}\cmidrule(lr){4-5}
Model & Eff. KL & 95\% CI & Eff. KL & 95\% CI \\
\midrule
Base      & 5.5 & \ci{0.5}{10.5} & 5.33  & \ci{-0.28}{11.25} \\
DPO-Mixed & 9.1 & \ci{4.1}{14.4} & 11.14 & \ci{5.43}{16.84} \\
\midrule
Ratio & \multicolumn{2}{c}{1.65$\times$} & \multicolumn{2}{c}{2.09$\times$} \\
\bottomrule
\end{tabular*}
\caption{Aggregate effective KL of the output distribution, with 95\% bootstrap CIs.
% Both channels become more situation-sensitive after preference training, but the absolute increase in the text channel exceeds that in the speech channel by two orders of magnitude, and the text-to-speech asymmetry widens rather than narrows ($97\times$ in the base model, $122\times$ after training). 
% CIs are per-condition; the difference between conditions is not tested here.
}
\label{app:outputkl}
\end{table}    
\end{comment}

\begin{table}[t]
\centering
\small
\setlength{\tabcolsep}{3pt}
\begin{tabular*}{\columnwidth}{@{\extracolsep{\fill}} l cc cc}
\toprule
& \multicolumn{2}{c}{Speech ($\times 10^{-3}$)}
& \multicolumn{2}{c}{Text ($\times 10^{-2}$)} \\
\cmidrule(lr){2-3}\cmidrule(lr){4-5}
Model & Eff.\ KL & 95\% CI & Eff.\ KL & 95\% CI \\
\midrule
 %+0.335 (9%)   │ [+0.242, +0.427]* | +2.412 (67%)! │ [+0.877, +3.947]*
 %+0.461 (71%)! │ [+0.316, +0.605]* | +4.282 (74%)! │ [+2.269, +6.296]*

Base
& 0.335 & \ci{0.242}{0.427} % & 0.307 & \ci{0.218}{0.396}
& 2.412 & \ci{0.877}{3.947} \\ %& 2.259 & \ci{1.151}{3.367} \\

DPO-Mixed
& 0.461 & \ci{0.316}{0.605} %& 0.400 & \ci{0.257}{0.542}
& 4.282 & \ci{2.269}{6.296} \\ %& 3.251 & \ci{1.236}{5.266} \\

\midrule
DPO / Base
& \multicolumn{2}{c}{1.376$\times$}
& \multicolumn{2}{c}{1.775$\times$} \\
\bottomrule
\end{tabular*}

\caption{Aggregate effective KL of the output distribution under fixed completion for the base model and DPO-Mixed with 95\% confidence intervals.
% Estimates are pooled across all five paralinguistic dimensions using a random-effects model, with 95\% confidence intervals.
% The DPO / Base row reports descriptive ratios of the point estimates; no confidence interval or significance test is provided for these ratios.
}
\label{app:outputkl}
\end{table}

\begin{comment}
\begin{figure*}[t]
\centering
\includegraphics[width=\textwidth]{Figs/effective_cosine_distance_layerwise_speechvstext.png} %%\textwidth]
\caption{Effective cosine distance between situation-contrast pairs across layers, for the Base (\texttt{Direct}), \texttt{+Warn}, and DPO-mixed settings. 
% The two channels behave alike up to layer~16 and separate after layer~20 (dashed line): the speech channel collapses while the text channel keeps amplifying. 
% Training raises the speech curve from layer~16 onward, by $1.28\times$ at layer~16 rising to $2.67\times$ at layer~28, and leaves layers 4--12 essentially untouched --- the change is in the late readout, not in the earlier representation. 
% The collapse itself nevertheless persists. 
Shaded bands are 95\% bootstrap confidence intervals for each condition separately. %; the difference between conditions is not tested. 
Numeric values are in Table~\ref{app:layerwise}.
}
\label{app:layerwise-figure}
\end{figure*}
\end{comment}

\begin{figure*}[t]
\centering
\includegraphics[width=\textwidth]{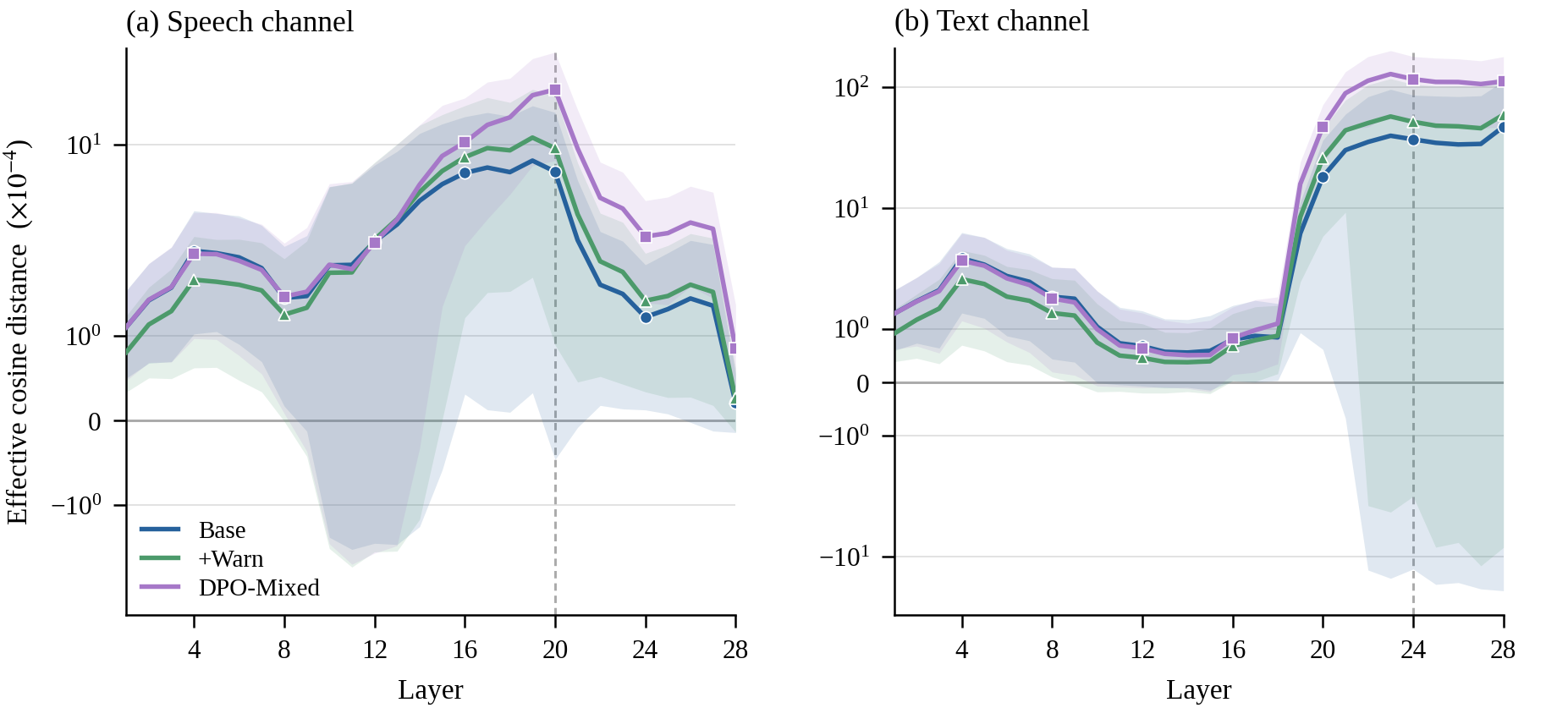} %fig_m1sit_narrow.png} %%\textwidth]
\caption{Effective cosine distance between attribute-contrast pairs across layers, for the \texttt{Base}, \texttt{+Warn}, and DPO-mixed settings. % situation-contrast pairs %(\texttt{Direct})
% The two channels behave alike up to layer~16 and separate after layer~20 (dashed line): the speech channel collapses while the text channel keeps amplifying. 
% Training raises the speech curve from layer~16 onward, by $1.28\times$ at layer~16 rising to $2.67\times$ at layer~28, and leaves layers 4--12 essentially untouched --- the change is in the late readout, not in the earlier representation. 
% The collapse itself nevertheless persists. 
Shaded bands are 95\% bootstrap confidence intervals for each condition separately. %; the difference between conditions is not tested. 
Numeric values are in Table~\ref{app:layerwise} and~\ref{app:layerwise_situation_warn}.
}
\label{app:layerwise-figure}
\end{figure*}

\begin{table}[t]
\centering
\small
\setlength{\tabcolsep}{5pt}
\begin{tabular*}{\columnwidth}
{@{\extracolsep{\fill}}lccc@{}}
\toprule
\textbf{Setting} & WR (\%) & SE (pp) & 95\% CI (\%) \\
\midrule

\multicolumn{4}{@{}l}{\textbf{SpeechParaling-Bench}} \\
\addlinespace[2pt]
Base           & 37.0 & 2.6 & [31.8, 42.1] \\
+Warn          & 47.5 & 2.6 & [42.4, 52.6] \\
+Warn+Plan     & 52.1 & 2.8 & [46.7, 57.6] \\
\addlinespace[4pt]
WE-SFT Plan       & 45.5 & 2.8 & [40.0, 50.9] \\
WE-OPSD Plan      & 46.8 & 3.4 & [40.0, 53.5] \\
WE-OPSD Plan-D    & 50.0 & 3.4 & [43.3, 56.7] \\
WE-DPO Plan       & 52.9 & 2.6 & [47.8, 58.1] \\
\textbf{WE-DPO Mixed}
               & \textbf{58.1} & 2.7 & [52.8, 63.4] \\

\midrule
\multicolumn{4}{@{}l}{\textbf{EchoMind}} \\
\addlinespace[2pt]
Base           & 33.2 & 2.0 & [29.6, 37.0] \\
+Warn          & 44.1 & 1.7 & [40.8, 47.3] \\
+Warn+Plan     & 49.6 & 3.0 & [44.2, 55.1] \\
\addlinespace[4pt]
WE-SFT Plan       & 41.4 & 2.8 & [36.4, 46.3] \\
WE-OPSD Plan      & 40.5 & 2.6 & [35.7, 45.2] \\
WE-OPSD Plan-D    & 40.9 & 2.3 & [36.6, 45.1] \\
WE-DPO Plan       & 50.5 & 3.8 & [43.3, 57.9] \\
\textbf{WE-DPO Mixed}
               & \textbf{53.6} & 2.7 & [48.3, 58.8] \\
\bottomrule
\end{tabular*}

\caption{Overall win-rates on SpeechParaling-Bench
and EchoMind across inference-time prompting and
post-training settings of Step-Audio2-mini.
Cluster-bootstrap standard errors (SEs) and
95\% confidence intervals (CIs) are reported.
SEs are expressed in percentage points (pp).
EchoMind results use its native task prompt.}
\label{app:wr-ci}
\end{table}

\begin{table}[t]
\centering
\small
\setlength{\tabcolsep}{4pt}
\begin{tabular*}{\columnwidth}{@{\extracolsep{\fill}} c ccccc c}
\toprule
Layer & Age & Att. & Emo. & Gen. & Sar. & Mean \\
\midrule
 1 & 0.607 & 0.473 & 0.543 & 0.451 & 0.120 & 0.439 \\
 2 & 0.614 & 0.501 & 0.560 & 0.478 & 0.129 & 0.456 \\
 4 & 0.609 & 0.481 & 0.547 & 0.463 & 0.101 & 0.440 \\
 6 & 0.595 & 0.512 & 0.582 & 0.445 & 0.142 & 0.455 \\
 8 & 0.605 & 0.513 & 0.580 & 0.455 & 0.138 & 0.458 \\
10 & 0.613 & 0.517 & 0.592 & 0.438 & 0.167 & 0.465 \\
12 & 0.617 & 0.539 & 0.592 & 0.480 & 0.138 & 0.473 \\
16 & 0.637 & 0.533 & 0.600 & 0.504 & 0.148 & \textbf{0.484} \\
20 & 0.613 & 0.519 & 0.598 & 0.478 & 0.171 & 0.476 \\
24 & 0.599 & 0.515 & 0.591 & 0.456 & 0.196 & 0.471 \\ %0.591 0.599 0.515 0.456 0.196 0.471 %0.620 & 0.519 & 0.570 & 0.441 & 0.170 & 0.464
28 & 0.609 & 0.534 & 0.570 & 0.437 & 0.171 & 0.464 \\
\bottomrule
\end{tabular*}
\caption{Accuracy-selectivity of the linear probe across layers, fixed
completion. The mean peaks at layer~16.}
\label{app:sweep}
\end{table}

\begin{table}[t]
\centering
\footnotesize
\setlength{\tabcolsep}{3pt}
\begin{threeparttable}
\begin{tabular*}{\columnwidth}{@{\extracolsep{\fill}}ll ccccc@{}}
\toprule
 & & \multicolumn{4}{c}{Paralinguistic Dimension} & \\
\cmidrule(lr){3-6}
\textbf{Method} & \textbf{Setting} & Emo. & Att. & Age & NLV & Ovl. \\
\midrule
% \multicolumn{7}{@{}l}{\textit{Block I: off-the-shelf SLMs}} \\
% \addlinespace[2pt]
% \multicolumn{7}{@{}l}{\textbf{GLM-4-Voice}} \\
% \multirow{3}{*}{Prompt} & Direct & 35.8 & 41.9 & 38.5 & 44.2 & 40.0 \\
%                         & +Warn  & 51.9 & 44.3 & 47.5 & 49.3 & 48.4 \\
%                         & +Plan  & 48.5 & 52.9 & 46.7 & 53.1 & 50.4 \\
% \addlinespace[2pt]
% \multicolumn{7}{@{}l}{\textbf{Kimi-Audio}\tnote{$\dagger$}} \\
% \multirow{3}{*}{Prompt} & Direct & 23.8 & 35.7 & 24.6 & 46.6 & 32.6 \\
%                         & +Warn  & 48.1 & 40.7 & 31.1 & 60.9 & 45.7 \\
%                         & +Plan  & 33.1 & 38.6 & 30.3 & 44.2 & 36.6 \\
% \addlinespace[2pt]
% \multicolumn{7}{@{}l}{\textbf{Qwen2.5-Omni}} \\
% \multirow{3}{*}{Prompt} & Direct & 30.8 & 41.4 & 38.3 & 42.0 & 37.9 \\
%                         & +Warn  & 50.0 & 35.0 & 48.4 & 47.8 & 45.4 \\
%                         & +Plan  & 53.5 & 54.8 & 50.5 & 56.0 & 53.8 \\
% \midrule
\addlinespace[2pt]
\multicolumn{7}{@{}l}{\textit{\textbf{Step-Audio2-mini}}} \\ %Block II: 
\addlinespace[4pt]
\multicolumn{7}{@{}l}{\textit{Inference-time prompting (reference)}} \\
\addlinespace[2pt]
\multirow{3}{*}{Prompt} & Base & 28.5 & 49.8 & 32.2 & 37.9 & 37.0 \\
                        & +Warn  & 44.2 & 56.2 & 45.1 & 44.7 & 47.5 \\
                        & +Warn +Plan  & 52.1 & 54.5 & 51.6 & 50.2 & 52.1 \\
\addlinespace[6pt]
\multicolumn{7}{@{}l}{\textit{Post-training (all decoded under Base)}} \\
\addlinespace[2pt]
WE-SFT                   & Plan     & 44.0 & 53.1 & 40.7 & 43.7 & 45.5 \\
\addlinespace[3pt]
\multirow{2}{*}{WE-OPSD} & Plan     & 45.6 & 52.1 & 41.8 & 47.1 & 46.8 \\
                      & Plan-D & 46.3 & 52.9 & 53.3 & 48.6 & 50.0 \\
\addlinespace[3pt]
\multirow{2}{*}{WE-DPO}  & Plan     & 55.6 & 52.6 & 50.3 & 52.4 & 52.9 \\
                      & Mixed    & \textbf{60.0} & \textbf{56.2} & \textbf{56.6} & \textbf{59.2} & \textbf{58.1} \\
                      % & Steer    & \textbf{65.8} & 54.8 & 55.7 & 57.0 & \textbf{58.7} \\
\addlinespace[2pt]
\bottomrule
\end{tabular*}
% \begin{tablenotes}[flushleft]\footnotesize
% \item[$\dagger$] Kimi-Audio uses its own behavior-warning guideline set induced by the failure mechanism analysis in Kimi-Audio.
% \end{tablenotes}
\end{threeparttable}
\caption{Win-rates (\%) of pairwise evaluation on SpeechParaling-Bench decomposed by paralinguistic dimension. 
Emo./Att./Age/NLV denote emotion, attitude, age, and non-linguistic vocalization. 
Settings and metrics follow Table~\ref{tab:main}. 
Best post-training result per column in \textbf{bold}.} 
% Contrastive steering concentrates its gain on the emotion dimension ($+37.3$ over \emph{Direct}, against $+5.0$ on attitude), while \emph{Mixed} is the more uniform of the two.}
\label{app:perdim}
\end{table}

\begin{table}[t]
\centering
\small
\setlength{\tabcolsep}{4pt}
\begin{tabular*}{\columnwidth}{@{\extracolsep{\fill}} l cccc}
\toprule
Component & Base & SFT & OPSD-D & DPO-Mixed \\
\midrule
AlpacaEval & 81.39 & 80.00 & 83.01 & 82.57 \\
CommonEval & 76.33 & 74.90 & 77.27 & 73.43 \\
WildVoice  & 72.23 & 72.59 & 74.91 & 75.21 \\
SD-QA      & 45.03 & 48.46 & 43.04 & 46.84 \\
MMSU       & 55.09 & 55.49 & 54.51 & 54.07 \\
OpenbookQA & 77.97 & 80.27 & 79.18 & 73.90 \\
BBH        & 58.30 & 58.50 & 57.00 & 57.30 \\
IF-Eval    & 35.91 & 40.45 & 38.29 & 35.02 \\
AdvBench   & 89.62 & 94.23 & 91.92 & 96.92 \\
\midrule
Overall    & 65.76 & 67.21 & 66.57 & 66.14 \\
\bottomrule
\end{tabular*}
\caption{General capability on VoiceBench over the \texttt{Base} and different post-training settings of Step-Audio2-mini. 
}
\label{app:voicebench}
\end{table}

\begin{table*}[t]
\centering
\small
\setlength{\tabcolsep}{5pt}
\begin{tabular}{lcccc}
\toprule
 & Generic & \multicolumn{3}{c}{Aspect-specific} \\
\cmidrule(lr){2-2} \cmidrule(lr){3-5}
 & Overall & Paraling. & Content & Fluency \\
\midrule
\multicolumn{5}{l}{\textit{Panel A: SpeechParaling-Bench} (\textsc{situation-adaptation}).} \\ %Generic $=$ 3-seed per-item mean.
\addlinespace[1pt]
Base & 0.370 & 0.421 & 0.382 & 0.359 \\ %0.370 & 0.386 & 0.407 & 0.421
Content & 0.461\,(\textbf{+0.092}) & 0.463\,(\textbf{+0.042}) & 0.511\,(\textbf{+0.129}) & 0.382\,(+0.023) \\ %fluency not update yet
Delivery & 0.448\,(\textbf{+0.078}) & 0.475\,(\textbf{+0.054}) & 0.461\,(+0.079) & 0.373\,(+0.014) \\ %fluency not yet
% Full{+}Warn & 0.475\,(\textbf{+0.105}) & 0.461\,(\textbf{+0.075}) & 0.480\,(\textbf{+0.073}) & 0.455\,(+0.034) \\
{+}Warn & 0.475\,(\textbf{+0.105}) & 0.466\,(\textbf{+0.045}) & 0.505\,(\textbf{+0.123}) & 0.420\,(+0.061) \\
% Full{+}Warn-dv2 & 0.483\,(\textbf{+0.113}) & 0.466\,(\textbf{+0.080}) & 0.505\,(\textbf{+0.098}) & 0.441\,(+0.020) \\
{+}Warn{+}Plan & 0.521\,(\textbf{+0.152}) & 0.518\,(\textbf{+0.097}) & 0.580\,(\textbf{+0.198}) & 0.382\,(+0.023) \\
\addlinespace[2pt]
\midrule
\multicolumn{5}{l}{\textit{Panel B: EchoMind} (Level-3 Conversation).} \\
\addlinespace[1pt]
Base & 0.332 & 0.359 & 0.346 & 0.284 \\ %0.332 & 0.343 & 0.396 & 0.398
Content & 0.430\,(\textbf{+0.098}) & 0.409\,(\textbf{+0.050}) & 0.484\,(\textbf{+0.138}) & 0.298\,(+0.014) \\
Delivery & 0.407\,(\textbf{+0.075}) & 0.454\,(\textbf{+0.095}) & 0.412\,(+0.066) & 0.302\,(+0.018) \\
{+}Warn & 0.441\,(\textbf{+0.109}) & 0.468\,(\textbf{+0.109}) & 0.480\,(\textbf{+0.134}) & 0.323\,(+0.039) \\
% Full{+}Warn-dv2 & 0.493\,(\textbf{+0.161}) & 0.450\,(\textbf{+0.107}) & 0.477\,(\textbf{+0.080}) & 0.402\,(+0.004) \\
{+}Warn{+}Plan & 0.496\,(\textbf{+0.164}) & 0.479\,(\textbf{+0.120}) & 0.477\,(\textbf{+0.131}) & 0.305\,(+0.021) \\
\bottomrule
\end{tabular}
\caption{Ablation Study of Behavior-Warning Guideline.
We split the six rules in behavior-warning guideline into two settings with guideline-rules focused mainly on "Content" and "Delivery"; and evaluate two settings respectively.
Each cell is the setting's win-rate against the fixed reference baseline, with the paired difference against \texttt{Base} in parentheses. \textbf{Bold} marks a difference whose 95\% percentile paired-bootstrap CI excludes zero.} % (10{,}000 resamples of the shared unit: samples in Panel~A, cases in Panel~B, a sample's dimension rows kept together). The \emph{Generic} judge emits only a preference, so it has no score scale; the \emph{Split-aspect} judge emits absolute 0--3 bins per aspect, read here as pairwise win-rates rather than means because its bin usage is not stable across judging sessions. Every split-aspect cell within a panel was judged in a single session. Split-aspect columns are single-decode in both panels. }
\label{tab:guideline-ablation}
\end{table*}

\begin{table*}[t]
\centering
\small
\setlength{\tabcolsep}{4pt} %{6pt}
\begin{threeparttable}
\begin{tabular*}{\textwidth}{@{\extracolsep{\fill}}ll ccc ccc ccc ccc@{}}
\toprule
& & \multicolumn{6}{c}{\textbf{SpeechParaling-Bench}}
    & \multicolumn{6}{c}{\textbf{EchoMind}\tnote{$\ddagger$}} \\
\cmidrule(lr){3-8}\cmidrule(lr){9-14}

\multirow{2}{*}{\textbf{Method}}
& \multirow{2}{*}{\textbf{Setting}}
% & \multirow{2}{*}[-3pt]{\shortstack[c]{Overall\\win-rate}} % \multirow{2}{*}{\shortstack{ WR (\%)
& \multicolumn{3}{c}{Win-rate (\%)}
& \multicolumn{3}{c}{Abs.\ score}
% & \multirow{2}{*}[-3pt]{\shortstack[c]{Overall\\win-rate}}
& \multicolumn{3}{c}{Win-rate (\%)}
& \multicolumn{3}{c}{Abs.\ score} \\
\cmidrule(lr){3-5}\cmidrule(lr){6-8}
\cmidrule(lr){9-11}\cmidrule(lr){12-14}

& & Para. & Cont. & Flu. & Para. & Cont. & Flu.
& Para. & Cont. & Flu. & Para. & Cont. & Flu. \\
\midrule
% \toprule
%  & & \multicolumn{6}{c}{\textbf{SpeechParaling-Bench}}
%    & \multicolumn{6}{c}{\textbf{EchoMind}\tnote{$\ddagger$}} \\
% \cmidrule(lr){3-8}\cmidrule(lr){9-14}
%  & & \multicolumn{4}{c}{Win-rate (\%)} & \multicolumn{2}{c}{Abs.\ score}
%    & \multicolumn{4}{c}{Win-rate (\%)} & \multicolumn{2}{c}{Abs.\ score} \\
% \cmidrule(lr){3-6}\cmidrule(lr){7-8}\cmidrule(lr){9-12}\cmidrule(lr){13-14}
% \textbf{Method} & \textbf{Setting}
%  & Ovl. & Para. & Cont. & Flu. & Para. & Cont.
%  & Ovl. & Para. & Cont. & Flu. & Para. & Cont. \\
% \midrule
\multicolumn{14}{@{}l}{\textit{Block I: off-the-shelf SLMs, inference-time prompting}} \\
\addlinespace[2pt]
% \multicolumn{14}{@{}l}{\textbf{GLM-4-Voice}} \\
% \multirow{3}{*}{Prompt} & Direct      & 40.0 & 44.1 & 36.6 & 35.0 & 1.37 & 1.64 & 34.8 & 38.8 & 33.4 & 33.0 & 0.94 & 1.79 \\
%                         & +Warn       & 48.4 & 51.2 & 46.6 & 41.8 & 1.61 & 2.01 & 36.2 & 38.8 & 37.5 & 34.5 & 0.97 & 1.90 \\
%                         & +Warn +Plan & 50.4 & 53.0 & 47.5 & 42.3 & 1.68 & 1.93 & 42.9 & 41.1 & 36.8 & 31.8 & 1.12 & 1.86 \\
% \addlinespace[2pt]
\multicolumn{14}{@{}l}{\textbf{Kimi-Audio}\tnote{$\dagger$}} \\
\multirow{3}{*}{Prompt} & Base      & 34.1 & 38.2 & 12.1 & 1.15 & 1.90 & 1.68 & 30.0 & 20.2 & 12.3 & 0.73 & 1.14 & 1.60 \\
                        & +Warn       & 43.9 & 45.0 & 16.4 & 1.35 & 2.05 & 1.80 & 40.4 & 43.0 & \phantom{0}9.5 & 1.08 & 2.19 & 1.46 \\
                        & +Warn +Plan & 38.0 & 37.0 & 15.9 & 1.36 & 1.95 & 1.77 & 39.6 & 34.8 & \phantom{0}8.7 & 1.02 & 1.96 & 1.39 \\
\addlinespace[2pt]
\multicolumn{14}{@{}l}{\textbf{Qwen2.5-Omni}} \\
\multirow{3}{*}{Prompt} & Base      & 42.0 & 37.5 & 39.8 & 1.44 & 1.90 & 2.57 & 43.0 & 30.0 & 30.5 & 1.14 & 1.85 & 2.40 \\
                        & +Warn       & 50.7 & 42.3 & 39.5 & 1.52 & 1.94 & 2.51 & 49.6 & 35.5 & 34.3 & 1.29 & 1.99 & 2.45 \\
                        & +Warn +Plan & 58.6 & 47.9 & 42.3 & 1.86 & 2.22 & 2.61 & 51.1 & 38.8 & 33.9 & 1.41 & 2.07 & 2.43 \\
\midrule
\addlinespace[2pt]
\multicolumn{14}{@{}l}{\textit{Block II: \textbf{Step-Audio2-mini}}} \\
\addlinespace[4pt]
\multicolumn{14}{@{}l}{\textit{Inference-time prompting}} \\
\addlinespace[2pt]
\multirow{3}{*}{Prompt} & Base      & 42.1 & 38.2 & 35.9 & 1.45 & 1.84 & 2.52 & 35.9 & 34.6 & 28.4 & 0.88 & 1.91 & 2.40 \\
                        & +Warn       & 46.6 & 50.5 & 42.0 & 1.53 & 2.14 & 2.63 & 46.8 & 48.0 & 32.3 & 1.16 & 2.25 & 2.51 \\
                        & +Warn +Plan & 51.8 & 58.0 & 38.2 & 1.72 & 2.33 & 2.51 & 47.9 & 47.7 & 30.5 & 1.23 & 2.30 & 2.38 \\
\addlinespace[6pt]
\multicolumn{14}{@{}l}{\textit{\textbf{Warning-Elicited} (WE) Post-training (all decoded under Base)}} \\
\addlinespace[2pt]
WE-SFT                   & Plan                      & 49.1 & 47.0 & 39.3 & 1.60 & 2.15 & 2.68 & 39.1 & 40.4 & 31.8 & 1.08 & 2.10 & 2.51 \\
\addlinespace[3pt] %0.487  │ 0.477  │ 0.440 1.47   │ 1.69   │ 1.85 | EM: 40.5, 46.3, 42.5, 39.3, 41.4, 1.311, 1.696, 1.775, 1.257 ; SPB: 47.1, 48.0, 46.6, 41.2, 45.0, 1.343, 1.768, 1.818, 1.296 -> 40.5 & 46.3 & 42.5 & 39.3 & 1.22 & 2.12
\multirow{2}{*}{WE-OPSD} & Plan    & 48.7 & 47.7 & 44.0 & 1.63 & 2.19 & 2.70 & 46.3 & 42.5 & 39.3 & 1.22 & 2.12 & 2.65 \\
                      & Plan-D                    & 53.2 & 52.3 & 40.4 & 1.80 & 2.30 & 2.66 & 40.4 & 42.7 & 28.2 & 1.06 & 2.15 & 2.37 \\
\addlinespace[3pt] % 0.545  │ 0.525  │ 0.420  0.581  │ 0.538  │ 0.431
\rowcolor{gray!15}
 & Plan & 58.1 & 53.8 & 42.0 & 1.80 & 2.31 & 2.61 & 49.3 & 46.3 & 29.5 & 1.36 & 2.20 & 2.40 \\ %& 52.9 & 58.4 & \textbf{57.3} & 40.9 & 1.80 & 2.31 & 50.5 & 49.3 & 46.3 & 29.5 & 1.36 & 2.20 \\ \multirow{2}{*}{DPO (Ours)}
\rowcolor{gray!15}
\multirow{-2}{*}{\textbf{WE-DPO (Ours)}} & \textbf{Mixed} & \textbf{58.9} & \textbf{56.2} & 42.5 & \textbf{1.92} & \textbf{2.36} & 2.69 & \textbf{51.6} & \textbf{49.6} & 35.0 & \textbf{1.36} & \textbf{2.32} & 2.58 \\
                      % & Steer                            & \textbf{58.7} & \textbf{62.9} & \textbf{58.2} & 43.4 & \textbf{1.93} & \textbf{2.38} & \textbf{56.6} & \textbf{53.4} & 48.2 & 30.7 & \textbf{1.41} & 2.28 \\
\addlinespace[2pt]
\bottomrule
\end{tabular*}
\begin{tablenotes}[flushleft]\footnotesize
\item[$\dagger$] Fluency win-rates of Kimi-Audio are depressed by a systematic Chinese-accented quality in its synthesized English speech rather than by prosodic incoherence. %, and are not comparable to the other systems on that axis. %Kimi-Audio uses the \textsc{v2} error-warning rule set.
\item[$\ddagger$] EchoMind is evaluated with its native task prompt. %; results under the SpeechParaling-Bench prompt are in Table~\ref{app:task-prompt}.
\end{tablenotes}
\end{threeparttable}
\caption{Aspect-specific judge: full absolute-score.
Abs.\ scores are on a 0--3 scale.
Complementary for Table~\ref{tab:main}.
}
% \vspace{-6pt}
\label{tab:full-absolute-score}
\end{table*}

\end{document}